%% file: main.tex
\RequirePackage{fix-cm}
\documentclass[10pt,letterpaper]{article}

\usepackage{techreport}

\usepackage{microtype}
\usepackage{url}
\usepackage{booktabs}
\usepackage{amsfonts}
\usepackage{amsmath}
\usepackage{amssymb}
\usepackage{amsthm}
\usepackage{mathtools}
\usepackage{nicefrac}
\usepackage{multirow}
\usepackage{array}
\usepackage{graphicx}
\usepackage{enumitem}
\usepackage{flafter}
\usepackage{placeins}
\usepackage{colortbl}

\usepackage[colorlinks=true,linkcolor=linkink,citecolor=linkink,urlcolor=linkink]{hyperref}
\usepackage[capitalize,noabbrev]{cleveref}

\newtheorem{proposition}{Proposition}[section]

\AtBeginDocument{%
  \setlength{\abovedisplayskip}{4.5pt plus 1pt minus 1pt}%
  \setlength{\belowdisplayskip}{4.5pt plus 1pt minus 1pt}%
  \setlength{\abovedisplayshortskip}{3pt plus 1pt minus 1pt}%
  \setlength{\belowdisplayshortskip}{3pt plus 1pt minus 1pt}%
}

\input{math_commands}

\title{DSpine2: Scaling Speculative Decoding with Hybrid Linear-Sparse Context and Layer-Wise Propagation}

\newcommand{\affsup}[1]{\kern-0.05em\textsuperscript{\fontsize{5.4}{6.2}\selectfont #1}\kern-0.03em}
\author{%
  \parbox{\textwidth}{\raggedright
    \noindent\resizebox{\textwidth}{!}{%
      \fontsize{9.2}{11.2}\selectfont
      \textbf{Haohui Zhang}\affsup{1,2,*},\hspace{0.15em}%
      \textbf{Keyu Chen}\affsup{1,*,\dag},\hspace{0.15em}%
      \textbf{Bo Ke}\affsup{1,*},\hspace{0.15em}%
      \textbf{Yuchen Shi}\affsup{1,*},\hspace{0.15em}%
      \textbf{Jianfeng He}\affsup{1,*},\hspace{0.15em}%
      \textbf{Dahu Feng}\affsup{1,*},\hspace{0.15em}%
      \textbf{Wei Wen}\affsup{1,*},\hspace{0.15em}%
      \textbf{Di Yin}\affsup{1,*},\hspace{0.15em}%
      \textbf{Bo Jiang}\affsup{2,*},\hspace{0.15em}%
      \textbf{Ruizhi Qiao}\affsup{1,*,\ddag}%
    }\\[5pt]%
    {\fontsize{7.50}{10.0}\selectfont\color{inkbody}%
      \mbox{Zhifeng Shen\affsup{1}}, \hspace{0.05em}%
      \mbox{Wensheng Lu\affsup{1}}, \hspace{0.05em}%
      \mbox{Taian Guo\affsup{1}}, \hspace{0.05em}%
      \mbox{Longhui Zhang\affsup{1}}, \hspace{0.05em}%
      \mbox{Qiang Liu\affsup{1}}, \hspace{0.05em}%
      \mbox{Jiahao Wang\affsup{1}}, \hspace{0.05em}%
      \mbox{Shuhao Chen\affsup{1}}, \hspace{0.05em}%
      \mbox{Zhenglei Zhou\affsup{1}}, \hspace{0.05em}%
      \mbox{Xinpeng Zhang\affsup{1}}, \hspace{0.05em}%
      \mbox{Junru Lu\affsup{1}}, \hspace{0.05em}%
      \mbox{Lingfeng Qiao\affsup{1}}, \hspace{0.05em}%
      \mbox{Zihan Xu\affsup{1}}, \hspace{0.05em}%
      \mbox{Mengdan Zhang\affsup{1}}, \hspace{0.05em}%
      \mbox{Peixian Chen\affsup{1}}, \hspace{0.05em}%
      \mbox{Sihan Liu\affsup{1}}, \hspace{0.05em}%
      \mbox{Pengcheng Yang\affsup{1}}, \hspace{0.05em}%
      \mbox{Xiaoqian Ma\affsup{1}}, \hspace{0.05em}%
      \mbox{Ke Li\affsup{1}}, \hspace{0.05em}%
      \mbox{Weibo Gu\affsup{1}}, \hspace{0.05em}%
      \mbox{Fan Ye\affsup{1}}}%
  }%
}
\affiliations{%
  \textsuperscript{1}Tencent \hspace{1.5em} \textsuperscript{2}Shanghai Jiao Tong University\\[2pt]
  {\fontsize{7.35}{9.4}\selectfont\textcolor{slate500}{\textsuperscript{*}Core contributors \hspace{1.2em} \textsuperscript{\dag}Project lead \hspace{1.2em} \textsuperscript{\ddag}Corresponding author}}%
}

\begin{document}

\maketitle

\input{sections/0_abstract}
\input{sections/1_introduction}
\input{sections/2_architecture}
\input{sections/3_data_and_training}
\input{sections/4_specdiag}
\input{sections/5_experiments}
\input{sections/6_related_and_conclusion}

\bibliographystyle{plainnat}
\bibliography{references}

\clearpage
\appendix
\input{sections/A_appendix}

\end{document}

%% file: math_commands.tex
\newcommand{\R}{\mathbb{R}}

\newcommand{\I}{\mathbf{I}}
\newcommand{\Lmat}{\mathbf{L}}
\newcommand{\Smat}{\mathbf{S}}
\newcommand{\ehat}{\hat{\mathbf{e}}}
\newcommand{\evec}{\mathbf{e}}

\newcommand{\hvec}{\mathbf{h}}

\newcommand{\RMSNorm}{\mathrm{RMSNorm}}
\newcommand{\SiLU}{\mathrm{SiLU}}
\newcommand{\softmax}{\mathrm{softmax}}

\DeclareMathOperator*{\argmax}{arg\,max}

%% file: sections/0_abstract.tex
\begin{abstract}
Modern hybrid foundation models combine sparse or windowed attention caches with fixed-size recurrent linear states, creating two bottlenecks for parallel block speculative decoding. On the memory side, dedicated sliding-window attention (SWA) draft caches add serving overhead, complicate prefill-decode (PD) disaggregation, and degrade sharply on distant context-retrievable tokens, whereas drafters that share only target attention caches miss the query-resolved representations written into target linear states as the target processes the prompt. On the coordination side, parallel draft slots either lack intra-trunk interaction or pass post-FFN low-rank codes that blur token identity. We present \textbf{DSpine2}, a parallel block drafter built around Dual-Path Memory, which pairs shared target attention caches for direct prefix lookup with parallel continuation of target linear states carrying query-resolved context, and Token Spine, which passes sparse token expectations in native embedding space before the upper feed-forward layers ahead of Fused Readout. Across \texttt{Qwen4-35B-A3B}, \texttt{Qwen3.5-9B}, and \texttt{GLM-5.3-Flash}, DSpine2 outperforms SWA and shared-KV baselines across every evaluated domain and delivers up to $3.65\times$ end-to-end decoding speedup in SGLang. Scaling training to a $261\text{B}$-token $128\text{K}$ corpus further lifts \texttt{Qwen4-35B-A3B} acceptance from $4.25$ to $4.74$ Mean Accepted Length ($+11.6\%$) and leads our unified \texttt{SpecDiag} evaluation and token-level diagnostic framework, while transferring cleanly to \texttt{DeepSeek-V4.1-Flash}.
\end{abstract}

%% file: sections/1_introduction.tex
\section{Introduction}
\label{sec:intro}

Lossless speculative decoding accelerates autoregressive generation by proposing multiple continuation tokens with a lightweight drafter and verifying them in a single target pass~\citep{leviathan2023fast,chen2023accelerating}. Blockwise parallel drafters~\citep{stern2018blockwise,chen2026dflash} amortize draft cost further by predicting an entire block of future positions concurrently in one forward pass. Long-context application workloads increasingly test this paradigm across chain-of-thought reasoning, repository-scale software engineering and fill-in-the-middle edits, retrieval-augmented generation, and structured JSON or CLI tool use.

\begin{figure}[!t]
  \centering
  \includegraphics[width=\textwidth]{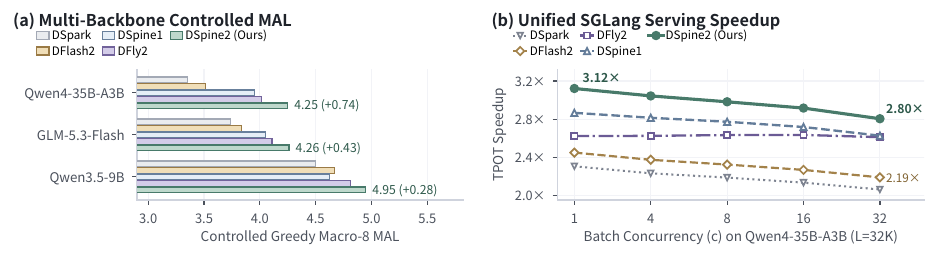}
  \caption{\textbf{Multi-backbone acceptance and unified SGLang serving speedup.} (a)~Controlled greedy Mean Accepted Length (MAL) across three hybrid foundation models, with parenthetical gains measured over \texttt{DFlash2}. (b)~End-to-end Time-Per-Output-Token (TPOT) speedup across batch concurrencies on \texttt{Qwen4-35B-A3B} in SGLang.}
  \label{fig:hero}
\end{figure}

In modern hybrid foundation models, sequence memory is split between attention key-value (KV) caches and fixed-size recurrent linear states: \texttt{Qwen4-35B-A3B}~\citep{qwen4_35b_a3b} interleaves Gated DeltaNet (GDN)~\citep{yang2025gated} layers with Qwen Sparse Attention (QSA); \texttt{Qwen3.5-9B}~\citep{qwen35_9b} pairs GDN with Grouped-Query Attention (GQA); and \texttt{GLM-5.3-Flash}~\citep{glm53_flash} combines Key-Driven Linear Attention (KDA) with Dynamic Sparse Multi-head Latent Attention (DSA-MLA). Existing parallel block drafters face two fundamental limitations on such targets. The first lies in prefix memory access. Maintaining a dedicated sliding-window attention (SWA)~\citep{beltagy2020longformer} draft cache consumes per-request memory and bandwidth at high concurrency. It also complicates prefill-decode (PD) disaggregated serving and recomputation-free agentic KV reuse~\citep{zheng2024sglang,chen2026attunerrecomputationfreeagenticcontext}: whenever prefill workers or context-reuse pipelines populate only target states, dedicated draft caches arrive unpopulated at decode time and force either extra draft-side prefill or cross-node draft KV transfer. Worse, once relevant context falls outside the local window, SWA drafters lose over $40\%$ of acceptance on context-retrievable tokens such as repository identifiers, API signatures, and cited passages (\cref{sec:exp_specdiag}). Conversely, sharing only target attention KV caches in place, as in \texttt{DFly2}\footnote{\url{https://github.com/Tencent/AngelSpec}.}, preserves stateless PD handoff but leaves target GDN or KDA states unread. As our causal interventions reveal (\cref{sec:arch_dual_path}), a hybrid target's two memory structures carry evidence at different prefix locations: shared attention KV gives the drafter direct access to selected source tokens, whereas upper recurrent linear states expose answer-dependent representations written as the target processes the current query.

The second limitation lies in intra-block token coordination. When a drafter predicts multiple future positions simultaneously in one trunk pass, downstream slots refine hidden representations without knowing which lexical branch earlier positions are committing to, causing multi-slot horizon drift and diffuse trunk logits. Although \texttt{DSpine1} introduced intra-trunk token passing across layers, it routes messages through a compressed low-rank code bottleneck after each layer's feed-forward network (FFN) at every trunk layer. Compressing token expectations into post-FFN latent codes blurs discrete token identity and prevents the high-capacity FFN blocks from nonlinearly integrating earlier lexical choices.

We introduce \textbf{DSpine2}, a parallel block drafter that addresses both bottlenecks through two architectural designs, yielding consistent acceptance and serving gains across hybrid backbones (\cref{fig:hero}). First, Dual-Path Memory shares upper-layer target attention KV caches directly in place while querying and advancing target linear states across draft positions in parallel via boundary-aligned causal filtering and closed-form compact-$\mathrm{WY}$ continuation~\citep{schreiber1989storage,yang2024parallelizing}. On hybrid targets, this in-place co-reading avoids dedicated draft KV caches and keeps drafting stateless under PD disaggregation while combining direct source-token lookup from shared attention KV with query-resolved representations from target recurrent states. Second, upgrading \texttt{DSpine1}'s post-FFN code bridge, Token Spine forms sparse shifted token expectations directly in the target's native embedding space and injects them before the upper feed-forward layers, allowing high-capacity FFNs to integrate predecessor lexical commitments nonlinearly ahead of Fused Readout.

\begin{figure}[!t]
  \centering
  \includegraphics[width=\textwidth]{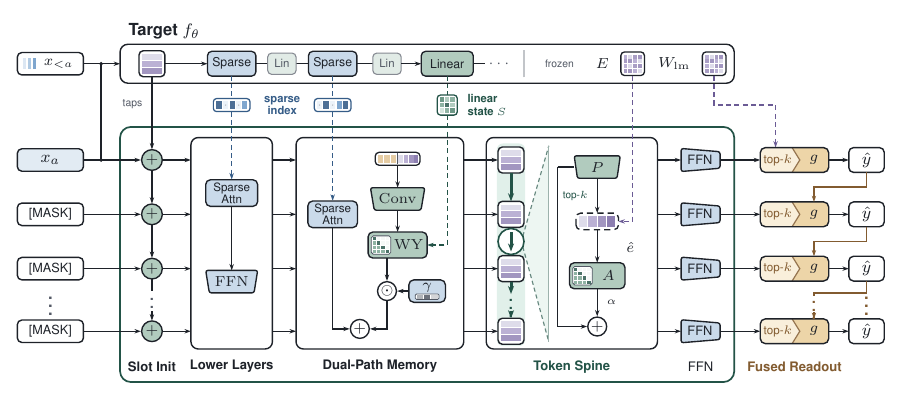}
  \caption{\textbf{DSpine2 architecture.} Coupled to frozen target $f_\theta$, DSpine2 initializes anchor $x_a$ and parallel \texttt{MASK} slots with intermediate target hidden taps (\textsf{Slot Init}), reads shared target attention caches in \textsf{Lower Layers}, and co-reads shared attention caches alongside target recurrent linear state $S$ via boundary-aligned causal filtering (\textsf{Conv}), closed-form $\mathrm{WY}$ continuation, and channel gate $\gamma$ in \textsf{Dual-Path Memory}. In the upper trunk layers, \textsf{Token Spine} projects states through $P$ to gather top-$k$ expectations $\hat{e}$ from frozen $E$ and injects causal cross-attention $A$ scaled by $\alpha$ ahead of the \textsf{FFN}. Final trunk states enter \textsf{Fused Readout}, combining parallel top-$k$ shortlist extraction over frozen $W_{\mathrm{lm}}$ with sequential one-hop refinement $g$ conditioned on each slot's selected predecessor $\hat{y}$.}
  \label{fig:arch}
\end{figure}

Our main contributions are fourfold:
\begin{itemize}[leftmargin=1.5em,itemsep=1pt,topsep=1.5pt]
  \item \textbf{Role of target linear states in speculative drafting.} Through prefix-swap and write-suppression diagnostics (\cref{sec:arch_dual_path,sec:exp_ablation}), we show that shared attention KV and target recurrent linear states carry evidence along complementary paths: attention KV provides direct lookup of selected source records, whereas upper recurrent states expose query-resolved, answer-dependent features written as the target processes the query and recent pre-anchor context. Building on this finding, Dual-Path Memory queries and advances target linear states across parallel draft positions in closed form without dedicated draft KV caches or PD-disaggregation draft prefill.
  \item \textbf{DSpine2 architecture and unified SGLang serving acceleration.} Combining Dual-Path Memory, Token Spine, and Fused Readout (\cref{sec:arch}), DSpine2 generalizes cleanly across \texttt{Qwen4-35B-A3B}, \texttt{Qwen3.5-9B}, \texttt{GLM-5.3-Flash}, and \texttt{DeepSeek-V4.1-Flash}, outperforming SWA and shared-KV baselines across every evaluated domain and delivering up to $3.65\times$ end-to-end decoding speedup in SGLang (\cref{sec:exp_multibackbone,sec:exp_overhead}).
  \item \textbf{Large-scale two-phase data scaling.} We curate a decontaminated $261\text{B}$-token two-phase $128\text{K}$ foundation-and-annealing corpus spanning long documents, repository code, multi-step reasoning, and multimodal vision-language trajectories (\cref{sec:data_corpus}). Scaling DSpine2 on this corpus lifts eight-suite greedy acceptance on \texttt{Qwen4-35B-A3B} from $4.25$ to $4.74$ MAL ($+11.6\%$) and generalizes strongly to long-context agentic and multimodal workloads (\cref{sec:exp_specdiag}).
  \item \textbf{\texttt{SpecDiag} unified evaluation and token-level attribution framework.} Moving beyond short, single-turn benchmarks and opaque scalar averages, we introduce \texttt{SpecDiag} (\cref{sec:specdiag}), pairing a $3{,}300$-trajectory $128\text{K}$ long-horizon and multimodal suite with four-layer token-level attribution across capability domains, internal \texttt{<think>} cognitive categories, prefix retrieval distances, and first-rejection root causes.
\end{itemize}

%% file: sections/2_architecture.tex
\section{DSpine2 Architecture}
\label{sec:arch}

At each speculative decoding step following a verified anchor token $x_a$ at sequence index $a$, DSpine2 processes $B$ parallel draft slots $i \in \{0,\dots,B-1\}$ to propose continuation tokens $\hat{y}_1, \dots, \hat{y}_B$ ($B = 7$ on the three hybrid backbones and $B = 8$ on \texttt{DeepSeek-V4.1-Flash}, where block size $B$ denotes proposed draft tokens excluding the anchor; \cref{fig:arch}), which the target verifies alongside $x_a$ in a single pass. Every instantiation shares the target model's frozen input embedding matrix $\mathbf{E} \in \R^{|\mathcal{V}| \times d}$ and language-model head $\mathbf{W}_{\mathrm{lm}} \in \R^{|\mathcal{V}| \times d}$ directly in place without vocabulary duplication. On hybrid backbones, DSpine2 reads target memory directly in place without a dedicated draft KV cache---allowing decode workers in PD-disaggregated deployments to draft immediately from transferred target states without draft-side prefill---while on attention-only \texttt{DeepSeek-V4.1-Flash} it pairs shared sparse MLA retrieval with a compact $128$-token local SWA cache. During training, known teacher predecessors let the trunk and one-hop readout execute in a single parallel pass; during serving, the parallel trunk and $B$ lightweight one-hop readout updates run inside one static CUDA Graph.

\subsection{Slot Initialization and Unified Backbone Instantiation}
\label{sec:arch_backbone}

At slot initialization (\textsf{Slot Init} in \cref{fig:arch}), DSpine2 normalizes intermediate target hidden-state taps captured during the previous verification step, projects them through a rank-$512$ $\SiLU$ bottleneck, and fuses them with the target's final hidden state (\cref{app:arch_entry}). Anchor row $i = 0$ adds this fused context through a zero-initialized channel gate so initialization preserves $\evec(x_a)$, while rows $i \in \{1,\dots,6\}$ combine anchor-scaled learned slot states with per-slot context adapters. Each trunk layer $\ell \in \{0,\dots,L-1\}$ applies Rotary Position Embedding (RoPE)~\citep{su2024roformer}, a two-tap depthwise sublayer convolution, target memory reading, and a SwiGLU feed-forward block, replaced by a Mixture-of-Experts (MoE) block on \texttt{DeepSeek-V4.1-Flash}. \Cref{tab:arch_instantiations} summarizes how DSpine2 instantiates across four distinct target architectures.

\begin{table}[!ht]
  \centering
  \caption{\textbf{Unified DSpine2 instantiation across four foundation backbones} ($B = 7$ proposed draft tokens on hybrid backbones and $B = 8$ on \texttt{DeepSeek-V4.1-Flash}; shared frozen $\mathbf{E}$ and $\mathbf{W}_{\mathrm{lm}}$). Active exported parameter counts are listed.}
  \label{tab:arch_instantiations}
  \footnotesize
  \renewcommand{\arraystretch}{1.15}
  \setlength{\tabcolsep}{2.407pt}
  \begin{tabular}{lllllr}
    \toprule
    \textbf{Target Backbone} & \textbf{Target Memory} & \textbf{Draft Trunk} & \textbf{Dual-Path Memory} & \textbf{Spine \& Readout} & \textbf{Params} \\
    \midrule
    \texttt{Qwen4-35B-A3B} & $30\text{ GDN} + 10\text{ QSA}$ & $5\text{L}$ Dense-$6144$ & $5{\times}\text{QSA} + \text{GDN }(34,38)$ & $2$-Hop + Top-1K Readout & $561.0\text{M}$ \\
    \texttt{Qwen3.5-9B} & $24\text{ GDN} + 8\text{ GQA}$ & $5\text{L}$ Dense-$8192$ & $5{\times}\text{GQA}_{\text{2K}} + \text{GDN }(26,30)$ & $2$-Hop + Top-1K Readout & $1{,}359.9\text{M}$ \\
    \texttt{GLM-5.3-Flash} & $34\text{ KDA} + 11\text{ DSA}$ & $5\text{L}$ Dense-$12288$ & $5{\times}\text{DSA} + \text{KDA }(42,44)$ & $2$-Hop + Top-1K Readout & $2{,}035.3\text{M}$ \\
    \texttt{DeepSeek-V4.1-Flash} & MLA + MoE (Attn) & $3\text{L}$ MoE + SWA-$128$ & Shared MLA ($\gamma^{(\ell)}{=}\mathbf{0}$) & $2$-Hop + Top-1K Readout & --$^\dagger$ \\
    \bottomrule
  \end{tabular}\par
  \vspace{3pt}
  {\scriptsize \raggedright $^\dagger$Attention-only target without recurrent linear states; Dual-Path Memory reduces to shared sparse MLA retrieval paired with a $128$-token local SWA window while Token Spine and Fused Readout remain identical (\cref{sec:exp_specdiag}).\par}
\end{table}

\subsection{Dual-Path Memory}
\label{sec:arch_dual_path}

\begin{figure}[!t]
  \centering
  \includegraphics[width=\textwidth]{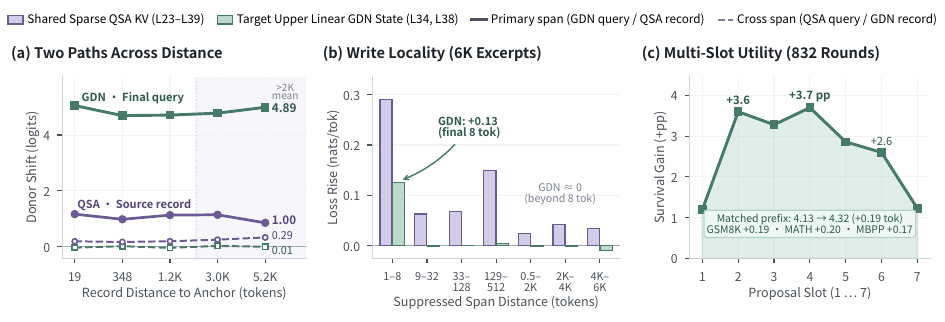}
  \caption{\textbf{Complementary prefix paths and drafting utility of target linear states on frozen \texttt{Qwen4-35B-A3B} and DSpine2} (full protocol in \cref{app:arch_dual_path}). (a)~Across retrieval distances up to $5.2\text{K}$ tokens, swapping cached K/V in the distant source record shifts first-slot preference through shared Sparse QSA ($1.00$ vs.\ $0.01$ logits beyond $2\text{K}$), whereas swapping recurrence inputs across the final query shifts preference strongly through upper Linear GDN ($4.89$ vs.\ $0.29$ logits). (b)~Suppressing prefix value writes on natural $6\text{K}$-token excerpts concentrates GDN loss sensitivity in the final eight pre-anchor tokens ($+0.13$~nats/token). (c)~Restoring historical pre-anchor GDN states at fixed verification boundaries lifts multi-slot survival by up to $+3.7$ percentage points ($4.13 \to 4.32$ matched tokens).}
  \label{fig:dual_path_probes}
\end{figure}

\paragraph{Why linear states remain necessary alongside shared attention KV.}
Once a drafter shares the target model's attention KV caches directly in place, a natural question arises: why read the target's recurrent linear states at all? Consider a long-context lookup prompt containing hundreds of key-value entries---such as \texttt{R201 = yellow} placed thousands of tokens earlier---and ending with the query \texttt{Requested record: R201 ... R201 =}, where the drafter must propose \texttt{yellow} immediately after the verified anchor \texttt{=}. In a hybrid backbone such as \texttt{Qwen4-35B-A3B} ($30$ GDN linear layers interleaved with $10$ sparse QSA layers), the two memory structures maintain fundamentally different views of this prefix. Attention KV caches retain explicit token-indexed key-value slots, enabling direct lookup of the distant \texttt{R201 = yellow} entry whenever those positions are selected. By contrast, each recurrent linear layer compresses the prefix into a single fixed-size state matrix $\Smat_{a-1}^{(\ell)} \in \R^{d_h \times d_h}$ per head whose early writes decay over long spans. Yet as the target model processes the final query \texttt{R201}, its earlier attention layers retrieve the distant value and its upper linear layers write a freshly resolved, query-conditioned representation into $\Smat_{a-1}^{(\ell)}$ right before the anchor. Reading only shared attention KV discards this pre-resolved summary and forces a shallow five-layer drafter to re-derive the multi-hop lookup from raw prefix tokens alone.

\paragraph{Causal prefix interventions and core findings.}
To test this hypothesis on frozen \texttt{Qwen4-35B-A3B} and DSpine2, we construct paired lookup prompts (\texttt{R201 = yellow} vs.\ \texttt{R201 = amber}) that share the exact same query suffix and verified anchor \texttt{=}, holding recipient hidden taps, sparse indices, and boundary states fixed (\cref{fig:dual_path_probes}; experimental details and secondary controls appear in \cref{app:arch_dual_path}). Because shared QSA stores per-token slots whereas upper GDN ($L34, L38$) stores only a fixed-size state matrix $\Smat_{a-1}^{(\ell)}$, we intervene on the two paths according to their state structure: for QSA, we directly substitute the donor's cached key-value entries at the target span; for GDN, we substitute the donor's per-step recurrence inputs (projected keys, values, decay factors, and write gates) only at the target span, replay the GDN state recurrence from the start of the prefix up to index $a - 1$ to recompute $\tilde{\Smat}_{a-1}^{(\ell)}$, and feed this recomputed state matrix to the drafter.

First-slot logit shifts toward the donor answer reveal a clear double dissociation (\cref{fig:dual_path_probes}a). Beyond $2\text{K}$-token distance, swapping the distant source record shifts draft preference through shared QSA ($1.00$ logits) while leaving upper GDN unchanged ($0.01$ logits). Conversely, swapping recurrence inputs across the final query span shifts preference strongly through upper GDN ($4.89$ logits vs.\ $0.29$ through QSA), remaining invariant across retrieval distances up to $5\text{K}$ tokens even though the query tokens themselves are identical across paired runs. Two complementary probes confirm that this mechanism generalizes to natural generation: suppressing prefix value writes across free-form long-text excerpts concentrates GDN loss sensitivity within the final eight pre-anchor tokens ($+0.13$~nats/token while remaining near zero on distant spans; \cref{fig:dual_path_probes}b), and restoring pre-anchor GDN states at fixed verification boundaries consistently improves multi-slot draft survival across reasoning and coding benchmarks ($+0.19$ matched tokens per round; \cref{fig:dual_path_probes}c). Together, these results show that shared attention KV provides direct lookup of distant source tokens, whereas upper recurrent linear states carry a localized, query-resolved representation accumulated immediately before the anchor.

\paragraph{From observation to Dual-Path Memory design.}
Dual-Path Memory maps these three empirical properties directly into the draft trunk (\cref{fig:arch}). First, reflecting the division between distant token lookup and query-resolved state (\cref{fig:dual_path_probes}a), lower trunk layers read only the target's shared attention caches in place---sparse QSA on \texttt{Qwen4-35B-A3B}, sink-windowed GQA on \texttt{Qwen3.5-9B}, and compressed DSA-MLA latents on \texttt{GLM-5.3-Flash}---while upper trunk layers co-read shared attention caches alongside the target's upper linear states $\Smat_{a-1}^{(\ell)}$. Second, because GDN sensitivity concentrates in the immediate pre-anchor window (\cref{fig:dual_path_probes}b), Dual-Path Memory aligns the boundary transition by prepending the target's last three same-document pre-anchor states to the seven draft states before a four-tap causal convolution $\mathrm{Conv}_4$, $\SiLU$ activation, and per-head $\ell_2$ query/key normalization. Third, to sustain multi-slot survival across all seven proposed tokens (\cref{fig:dual_path_probes}c) without sequential seven-step unrolling, Dual-Path Memory advances $\Smat_{a-1}^{(\ell)}$ in parallel via compact-$\mathrm{WY}$ delta-rule continuation~\citep{schreiber1989storage,yang2024parallelizing}. Because within-block key overlaps and cumulative log-decays form a $7\times 7$ strictly lower-triangular matrix $\Lmat$ satisfying $\Lmat^7 = \mathbf{0}$, the inverse factors in closed form as $(\I + \Lmat)^{-1} = (\I - \Lmat)(\I + \Lmat^2)(\I + \Lmat^4)$ and evaluates in four $7\times 7$ matrix multiplications (\cref{prop:nilpotent} in \cref{app:arch_dual_path}, complementing target-side tree $\mathrm{WY}$ verification~\citep{ghantasala2026treewy}). Each upper trunk layer blends both memory paths via
\begin{equation}
  \hvec^{(\ell)} \leftarrow \hvec^{(\ell)} + \mathrm{Attn}_{\mathrm{shared}}\!\bigl(\hvec^{(\ell)},\, \mathcal{M}_{\mathrm{kv}}^{(\ell)}\bigr) + \boldsymbol{\gamma}^{(\ell)} \odot \mathrm{LinState}_{\mathrm{WY}}\!\bigl(\SiLU(\mathrm{Conv}_4(\hvec^{(\ell)})),\, \Smat_{a-1}^{(\ell)}\bigr),
  \label{eq:dual_path}
\end{equation}
where $\boldsymbol{\gamma}^{(\ell)} \in \R^d$ is a lightweight channelwise gate---implemented as a static vector $\boldsymbol{\gamma}^{(\ell)} = \mathbf{g}_{\mathrm{base}}^{(\ell)}$ on \texttt{Qwen4-35B-A3B} and modulated by a two-scalar attention-sink factor~\citep{xiao2024efficient} on \texttt{Qwen3.5-9B} and \texttt{GLM-5.3-Flash} (\cref{app:arch_dual_path}).

\subsection{Token Spine}
\label{sec:arch_spine}

In parallel block drafting, all seven active rows update hidden representations simultaneously inside a single trunk pass; without intra-trunk token passing, downstream rows refine features blind to which lexical branch earlier positions favor, scattering probability mass across incompatible continuations before readout. Prior intra-trunk coordination in \texttt{DSpine1} exchanges compressed $512$-dimensional latent codes after each layer's FFN across all five layers, which blurs discrete token identity through a low-rank bottleneck and prevents the high-capacity FFN from nonlinearly integrating predecessor choices. Conversely, averaging soft embeddings across thousands of vocabulary entries dilutes token identity in long-tail noise and incurs an expensive shortlist-wide matrix multiply.

DSpine2 addresses both issues with Token Spine, placed only in the upper two trunk layers immediately after \cref{eq:dual_path} and before each layer's SwiGLU FFN (\cref{fig:arch}). Sender rows $s \in \{0,\dots,5\}$ pass normalized post-attention states through a low-rank $\SiLU$ translator $P$ (\cref{app:arch_dual_path}) to score a static $8{,}192$-token frequent shortlist $\mathcal{C}_{\mathrm{core}}$, retain only the top-$k$ ($k = 16$) highest-scoring tokens $\mathrm{Top16}_s^{(\ell)} \subset \mathcal{C}_{\mathrm{core}}$, and renormalize probabilities $\tilde{p}_s^{(\ell)}(v)$ over those $16$ entries to form a shifted soft-token embedding $\ehat_{s+1}^{(\ell)}$ in the target's native embedding space, anchored by $\ehat_0^{(\ell)} = \evec(x_a)$. An eight-head $7\times 7$ causal ALiBi~\citep{press2022train} cross-attention module $A$ aggregates $\bar{\ehat}_{0:i}^{(\ell)}$ and writes an $\mathrm{RMS}$-scaled residual directly into the pre-FFN state:
\begin{equation}
  \ehat_{s+1}^{(\ell)} = \sum_{v \in \mathrm{Top16}_s^{(\ell)}} \tilde{p}_s^{(\ell)}(v)\,\evec(v),
  \qquad
  \hvec_{\mathrm{pre\text{-}FFN}, i}^{(\ell)} = \hvec_i^{(\ell)} + \alpha_\ell\,\mathrm{RMS}(\hvec_i^{(\ell)})\,\mathbf{W}_{\mathrm{sp}}^{(\ell)}\,\mathrm{CausalAttn}_{7\times 7}\!\bigl(\bar{\hvec}_i^{(\ell)},\, \bar{\ehat}_{0:i}^{(\ell)}\bigr),
  \label{eq:spine}
\end{equation}
where $\bar{\mathbf{x}} = \RMSNorm(\mathbf{x})$ and $\alpha_\ell \in \R$ is a learned hop scale. Injecting \cref{eq:spine} before the FFN lets the upper two SwiGLU blocks integrate predecessor lexical commitments nonlinearly with unit backward gradient scale, replacing an $8{,}192$-way dense shortlist multiply with a $16$-token gather.

\subsection{Fused Readout}
\label{sec:arch_tail}

After the final trunk layer produces raw states $\hvec_L \coloneqq \hvec_{\mathrm{raw}, 0:6}^{(L)}$, Fused Readout extracts a fixed candidate shortlist $\mathcal{C}_i = \mathrm{Top\text{-}1024}(\mathbf{W}_{\mathrm{lm}}\hvec_{\mathrm{raw}, i}^{(L)})$ across all seven rows simultaneously via a single parallel projection against frozen $\mathbf{W}_{\mathrm{lm}}$. Seeded by $y_0 = x_a$, sequential token selection over $i = 0,\dots,6$ applies a one-hop local SwiGLU update $g$ conditioned on $\bar{\hvec}_{\mathrm{raw}, i}^{(L)}$ and the frozen input embedding $\bar{\evec}(y_i)$ of the immediately chosen predecessor token to rescore $\mathcal{C}_i$:
\begin{equation}
  \tilde{\hvec}_i = \hvec_{\mathrm{raw}, i}^{(L)} + \mathbf{W}_{\mathrm{down}}\!\Bigl(\SiLU\!\bigl(\mathbf{W}_{\mathrm{gate}}[\bar{\hvec}_{\mathrm{raw}, i}^{(L)};\, \bar{\evec}(y_i)]\bigr) \odot \mathbf{W}_{\mathrm{up}}[\bar{\hvec}_{\mathrm{raw}, i}^{(L)};\, \bar{\evec}(y_i)]\Bigr),
  \qquad
  \ell_{i+1}(v) = \mathbf{w}_{\mathrm{lm}}(v)^\top \tilde{\hvec}_i \;\; (v \in \mathcal{C}_i),
  \label{eq:tail}
\end{equation}
selecting $y_{i+1} = \argmax_{v \in \mathcal{C}_i}\ell_{i+1}(v)$ under greedy decoding or sampling from the softmax over $\mathcal{C}_i$ under stochastic decoding. Because \cref{eq:tail} depends only on row $i$'s trunk state $\hvec_{\mathrm{raw}, i}^{(L)}$ and immediate predecessor $y_i$, teacher-forced parallel training and step-by-step serving execute identically at every matching prefix position within a single static CUDA Graph (\cref{sec:exp_overhead}).

%% file: sections/3_data_and_training.tex
\section{Data Curation and Training Protocol}
\label{sec:data}

\subsection{Controlled Multi-Backbone On-Policy Corpora and Position-Aware Objective}
\label{sec:data_controlled}

To compare architectures cleanly across hybrid targets without confounding data differences, we train all controlled baselines and ablations on matched on-policy trajectory corpora generated directly by each frozen target model and decontaminated against an eight-benchmark $13$-gram index. Across the three hybrid backbones---\texttt{Qwen4-35B-A3B}, \texttt{Qwen3.5-9B}, and \texttt{GLM-5.3-Flash}---every drafter trains for five full epochs over $1.26\text{M}$ target trajectories spanning up to $32\text{K}$ context, where roughly two-thirds of trajectories include explicit reasoning traces and each epoch covers $8.4\text{B}$--$11.3\text{B}$ tokens. All models on a given target share the exact trunk width in \cref{tab:arch_instantiations}, a cosine learning-rate schedule decaying from $5\times 10^{-4}$ to $2.5\times 10^{-5}$ with $0.01$ weight decay, and identical random seeds.

\paragraph{Direct trunk supervision and \texttt{DPaCE-0.5} objective.}
Adapting Dynamic Position-Aware Cross-Entropy~\citep{wu2026dpace} into \texttt{DPaCE-0.5}, we supervise the Fused Readout distribution $p_{i+1}$ with a slot-wise blend of $0.10$ cross-entropy and $0.90$ $\ell_1$ probability matching weighted by detached cumulative overlap survival, together with a $0.05$ prefix-rejection penalty (\cref{app:arch_loss}). DSpine2 combines this readout loss with two auxiliary terms of weight $0.25$: forward Kullback-Leibler distillation over the static $\mathcal{C}_{\mathrm{core}}$ shortlist on the two Token Spine hops (\cref{eq:spine}), and full-vocabulary \texttt{DPaCE-0.5} supervision applied directly to the raw trunk logits $\mathbf{W}_{\mathrm{lm}}\hvec_{\mathrm{raw}}^{(L)}$. Supervising $\hvec_{\mathrm{raw}}^{(L)}$ directly aligns the trunk with Pass-1 candidate extraction, ensuring high-recall $\mathrm{Top\text{-}1024}$ shortlists from a single parallel $\mathbf{W}_{\mathrm{lm}}$ projection.

\subsection{Scaled $261\text{B}$-Token $128\text{K}$ Two-Phase Corpus on \texttt{Qwen4-35B-A3B}}
\label{sec:data_corpus}

To study large-scale parallel drafting across full $128\text{K}$-token horizons and multimodal inputs on \texttt{Qwen4-35B-A3B}, we curate a $261.2\text{B}$-token corpus of $16.26\text{M}$ sequences (\cref{tab:corpus}) spanning long documents, repository code, multi-step reasoning, and multimodal vision-language trajectories packed with image-atomic chunking and 3D Multimodal RoPE coordinates:
\begin{enumerate}[leftmargin=1.5em,itemsep=1.5pt,topsep=2pt]
  \item \textbf{Deduplication and language filtering.} Exact and near-duplicate windows and repetitive boilerplate spans are filtered, and combined language-tag, script, and character-set checks retain clean English, Chinese, and code sequences across the entire corpus.
  \item \textbf{Benchmark exclusion and contamination audits.} Curation enforces SHA-256 prompt-digest filters and our eight-suite $13$-gram index (\cref{app:datasets}), verified to produce zero overlap hits across both text and multimodal splits.
  \item \textbf{Two-phase curriculum and offline training.} Training is organized into disjoint Phase~1 Foundation data ($86.2\%$ of tokens) followed by reasoning- and code-dense Phase~2 Annealing data ($13.8\%$ of tokens), more than doubling the reasoning-token share among supervised positions from $24.1\%$ to $55.0\%$. We adopt an offline training pipeline across three epochs (\cref{sec:exp_specdiag}).
\end{enumerate}

\begin{table}[!ht]
  \centering
  \caption{\textbf{Two-phase $261.17\text{B}$-token $128\text{K}$ scaling corpus by task modality} ($16.26\text{M}$ total sequences across disjoint Phase~1 Foundation and Phase~2 Annealing splits). Token volume, corpus share, mean sequence length, supervised tokens, and internal \texttt{<think>} tokens are reported per modality slice.}
  \label{tab:corpus}
  \footnotesize
  \renewcommand{\arraystretch}{1.14}
  \setlength{\tabcolsep}{12.130pt}
  \begin{tabular}{lrrrrr}
    \toprule
    \textbf{Phase \& Modality} & \textbf{Total Tokens} & \textbf{Share} & \textbf{Mean Len.} & \textbf{Supervised} & \textbf{\texttt{<think>}} \\
    \midrule
    \multicolumn{6}{l}{\textit{Phase 1: Foundation Phase ($86.2\%$ of corpus)}} \\
    \quad Reasoning \& general text & $188.55\text{B}$ & $72.2\%$ & $38.5\text{K}$ & $46.77\text{B}$ & $15.20\text{B}$ \\
    \quad Long-context documents \& code & $20.34\text{B}$ & $7.8\%$ & $17.1\text{K}$ & $19.99\text{B}$ & $0.00\text{B}$ \\
    \quad Multimodal vision-language & $8.60\text{B}$ & $3.3\%$ & $2.2\text{K}$ & $1.70\text{B}$ & $0.24\text{B}$ \\
    \quad Math \& formal STEM & $7.53\text{B}$ & $2.9\%$ & $2.7\text{K}$ & $4.19\text{B}$ & $2.07\text{B}$ \\
    \cmidrule{1-6}
    \quad \textbf{Phase 1 Subtotal} & $\mathbf{225.02\text{B}}$ & $\mathbf{86.2\%}$ & $\mathbf{17.4\text{K}}$ & $\mathbf{72.65\text{B}}$ & $\mathbf{17.51\text{B}}$ \\
    \midrule
    \multicolumn{6}{l}{\textit{Phase 2: Annealing Phase ($13.8\%$ of corpus)}} \\
    \quad Long-horizon reasoning & $21.59\text{B}$ & $8.3\%$ & $42.3\text{K}$ & $5.02\text{B}$ & $3.72\text{B}$ \\
    \quad Math \& formal STEM & $7.91\text{B}$ & $3.0\%$ & $10.7\text{K}$ & $3.42\text{B}$ & $2.58\text{B}$ \\
    \quad Multimodal vision-language & $3.85\text{B}$ & $1.5\%$ & $2.1\text{K}$ & $0.68\text{B}$ & $0.18\text{B}$ \\
    \quad Repository code \& FIM & $2.80\text{B}$ & $1.1\%$ & $9.0\text{K}$ & $2.66\text{B}$ & $0.00\text{B}$ \\
    \cmidrule{1-6}
    \quad \textbf{Phase 2 Subtotal} & $\mathbf{36.15\text{B}}$ & $\mathbf{13.8\%}$ & $\mathbf{10.8\text{K}}$ & $\mathbf{11.78\text{B}}$ & $\mathbf{6.48\text{B}}$ \\
    \midrule
    \rowcolor{slatebg}
    \textbf{Combined Corpus ($16.26\text{M}$ sequences)} & $\mathbf{261.17\text{B}}$ & $\mathbf{100.0\%}$ & $\mathbf{16.1\text{K}}$ & $\mathbf{84.43\text{B}}$ & $\mathbf{23.99\text{B}}$ \\
    \bottomrule
  \end{tabular}
\end{table}

%% file: sections/4_specdiag.tex
\section{\texttt{SpecDiag}: Unified Evaluation and Token-Level Attribution}
\label{sec:specdiag}

\subsection{Motivation: Blind Spots of Conventional Speculative Evaluation}
\label{sec:specdiag_motivation}

Standard speculative decoding evaluations exhibit two structural blind spots when applied to modern reasoning and agentic foundation models. First, prevailing studies concentrate on short, single-turn benchmarks such as \texttt{GSM8K}, \texttt{HumanEval}, and \texttt{MT-Bench}, where prompts rarely exceed $1\text{K}$--$2\text{K}$ tokens and completions are self-contained. Because the entire prompt fits comfortably inside a local sliding window, such tasks hide the prefix-truncation cliff and memory-scaling trade-offs that govern real long-horizon workloads---including multi-file repository patching, fill-in-the-middle (FIM) code edits, multi-turn tool and CLI orchestration, $16\text{K}$--$128\text{K}$ document retrieval, strict JSON/SQL generation, and multimodal vision-language reasoning.

\begin{figure}[!t]
  \centering
  \includegraphics[width=\textwidth]{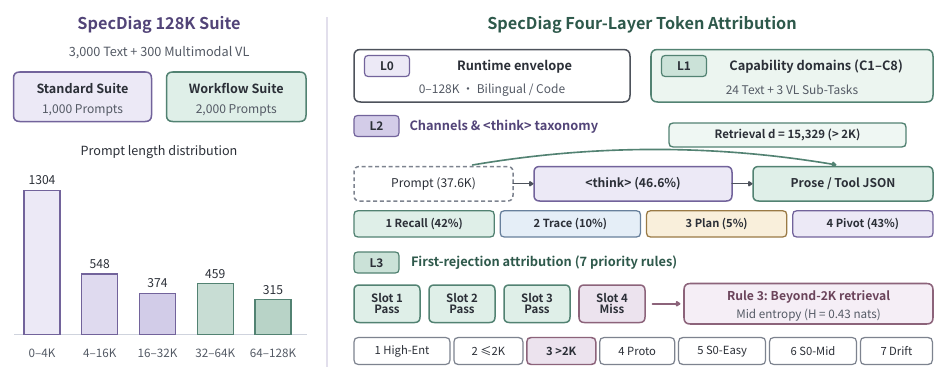}
  \caption{\textbf{\texttt{SpecDiag} $128\text{K}$ suite composition and four-layer token-level attribution.} Left: $1{,}000$ Standard Suite and $2{,}000$ Long-Horizon Workflow text trajectories spanning five context bands up to $128\text{K}$ tokens, accompanied by $300$ Multimodal VL trajectories. Right: Hierarchical \texttt{L0}--\texttt{L3} annotation decomposing runtime context, eight capability domains, output channels with four \texttt{<think>} cognitive categories ($12$ sub-scenarios), prefix retrieval distance $d$, and seven-rule first-rejection attribution.}
  \label{fig:taxonomy}
\end{figure}

Second, existing benchmarks report only a single trajectory-averaged acceptance scalar. Treating every generated token identically obscures where and why speculative drafting succeeds or fails. Modern reasoning models spend nearly half of their output budget inside internal \texttt{<think>} traces before emitting visible prose or structured tool calls, and token predictability within \texttt{<think>} varies dramatically between verbatim context verification and abrupt mid-thought pivots. Moreover, an aggregate acceptance drop cannot distinguish an irreducible high-entropy branch in the target distribution from preventable drafter bottlenecks such as out-of-window identifier lookup failures or multi-slot horizon drift across parallel draft positions. We design \texttt{SpecDiag} to close both gaps within one unified benchmark and token-level post-hoc attribution framework (\cref{fig:taxonomy}).

\subsection{Benchmark Suites and Evaluation Protocol}
\label{sec:specdiag_suites}

Our experimental evaluation pairs a controlled multi-backbone suite for cross-architecture studies with the full $128\text{K}$ \texttt{SpecDiag} diagnostic suite:
\begin{itemize}[leftmargin=1.5em,itemsep=1.5pt,topsep=2pt]
  \item \textbf{Controlled eight-suite multi-backbone protocol.} For controlled architecture comparisons and component ablations across \texttt{Qwen4-35B-A3B}, \texttt{Qwen3.5-9B}, and \texttt{GLM-5.3-Flash} (\cref{sec:exp_multibackbone,sec:exp_ablation}), we evaluate every checkpoint on $1{,}403$ contiguous target rollouts spanning five short-to-medium benchmarks---\texttt{GSM8K}~\citep{cobbe2021training}, \texttt{MBPP}, \texttt{HumanEval}~\citep{chen2021evaluating}, \texttt{MATH-500}, and \texttt{MT-Bench}~\citep{zheng2023judging}---and three long-context benchmarks---\texttt{LongSpec}~\citep{yang2026longspec}, \texttt{CodeSpan}, and \texttt{LongSWE-Bench}. We report unweighted Macro-8 Mean Accepted Length (MAL) and domain averages under greedy decoding and stochastic sampling ($T = 1.0$, $p = 0.95$, $k = 20$); across all three hybrid targets, offline greedy replay matches live step-by-step decoding with zero round-count discrepancy.
  \item \textbf{\texttt{SpecDiag} $128\text{K}$ long-horizon and multimodal suite.} To evaluate scaled drafting and perform token-level attribution across realistic context horizons (\cref{sec:exp_specdiag}; construction details in \cref{app:specdiag_details}), \texttt{SpecDiag} curates $3{,}000$ text trajectories across five context bands from $0$--$4\text{K}$ up to $64\text{K}$--$128\text{K}$ tokens alongside $300$ Multimodal VL trajectories covering UI-to-code, document/chart OCR, and visual STEM reasoning. The text corpus combines a $1{,}000$-prompt \textbf{Standard Suite} drawn from fifteen held-out academic splits with a $2{,}000$-prompt \textbf{Workflow Suite} of decontaminated long-horizon trajectories spanning multi-turn agent tool loops, repository edits, structured schemas, and long-document dialogue. Given $N_n$ scored output tokens and $R_n$ verification rounds on trajectory $n$, aggregate acceptance is $\mathrm{MAL} = (\sum_n w_n N_n) / (\sum_n w_n R_n)$, weighting the eight capability domains equally in Balanced MAL and weighting Workflow Suite strata by task-length and domain proportions in Workflow-Weighted MAL.
\end{itemize}

\subsection{Four-Layer Hierarchical Token Attribution}
\label{sec:specdiag_layers}

Every trajectory and generated token in \texttt{SpecDiag} receives deterministic post-hoc labels across four orthogonal layers (\cref{fig:taxonomy}):
\begin{enumerate}[leftmargin=1.5em,itemsep=2pt,topsep=2pt]
  \item \textbf{Layers \texttt{L0} and \texttt{L1}: Runtime envelope and capability domains.} Layer \texttt{L0} records prompt-length band ($0$--$4\text{K}$ through $64\text{K}$--$128\text{K}$), thinking mode, interaction depth, and language mix (English, Chinese, or bilingual code). Layer \texttt{L1} maps each trajectory into eight text capability pillars spanning $24$ sub-capabilities---\texttt{C1}~Code Generation, \texttt{C2}~Repository SWE \& FIM, \texttt{C3}~Agentic Tool \& CLI, \texttt{C4}~Math \& Logic, \texttt{C5}~Domain STEM, \texttt{C6}~Long-Context RAG, \texttt{C7}~Structured JSON/SQL, and \texttt{C8}~Bilingual Dialogue---plus Multimodal VL.
  \item \textbf{Layer \texttt{L2}: Stream channels and four-category \texttt{<think>} taxonomy.} Layer \texttt{L2} segments every output token stream into five structural channels: internal \texttt{<think>} traces ($46.6\%$ of generated tokens), visible response prose ($38.8\%$), structured \texttt{<tool\_call>} JSON payloads ($13.3\%$), FIM completions ($0.7\%$), and protocol control tokens ($0.6\%$). Because \texttt{<think>} accounts for nearly half of all output tokens yet spans heterogeneous reasoning behaviors, \texttt{SpecDiag} further classifies \texttt{<think>} spans into four cognitive categories covering twelve sub-scenarios:
  \begin{itemize}[leftmargin=1.3em,itemsep=1pt,topsep=1.5pt]
    \item \textbf{Grounded Recall \& Verification ($42.0\%$ of \texttt{<think>}):} verbatim code or passage quoting, checking stated prompt constraints and intermediate tool states, and rehearsing draft phrasing;
    \item \textbf{Code, Math \& Outline Tracing ($9.5\%$):} dry-running inline code or CLI snippets, symbolic and numerical formula derivation, and structured step-by-step outlining;
    \item \textbf{Step Planning \& Tool Selection ($5.0\%$):} selecting the next tool or file action and formulating high-level bilingual execution strategies;
    \item \textbf{Open Reasoning \& Reflective Pivots ($43.4\%$):} mid-thought self-corrections and pivots (such as \texttt{Wait} or \texttt{Actually}) alongside unconstrained deductive exploration, representing the highest-entropy reasoning regime.
  \end{itemize}
  \item \textbf{Layer \texttt{L3}: Prefix retrieval distance and first-rejection attribution.} At each output position, Layer \texttt{L3} locates the most recent causal $\ge 3$-gram prefix match whose continuation matches the target token to assign exact prefix retrieval distance $d$ across six regimes aligned to the $W = 2{,}048$ SWA boundary (\texttt{Novel}, $d \le 128$, $129$--$2\text{K}$, $2\text{K}$--$8\text{K}$, $8\text{K}$--$32\text{K}$, and $32\text{K}$--$128\text{K}$), alongside full-vocabulary target Shannon entropy $H_{\mathrm{tgt}}$. At the first rejected slot of every verification round, \texttt{SpecDiag} applies seven mutually exclusive, priority-ordered rules (\cref{tab:app_l3_rules}) to separate irreducible high-entropy target branching from in-window retrieval misses, beyond-$2\text{K}$ retrieval misses, protocol/path errors, slot-$0$ calibration errors, and multi-slot horizon drift.
\end{enumerate}

%% file: sections/5_experiments.tex
\section{Experimental Results}
\label{sec:exp}

We evaluate DSpine2 along four dimensions: controlled five-epoch multi-backbone comparisons across \texttt{Qwen4-35B-A3B}, \texttt{Qwen3.5-9B}, and \texttt{GLM-5.3-Flash} (\cref{sec:exp_multibackbone}); leave-one-out component ablations and linear-state diagnostics (\cref{sec:exp_ablation}); unified SGLang 1.0.0 draft latency, KV-paradigm memory scaling, and end-to-end TPOT speedups (\cref{sec:exp_overhead}); and large-scale $261\text{B}$-token scaling with token-level \texttt{SpecDiag} attribution and cross-family adaptation to \texttt{DeepSeek-V4.1-Flash} (\cref{sec:exp_specdiag}).

\subsection{Controlled Multi-Backbone Evaluation Across Three Hybrid Targets}
\label{sec:exp_multibackbone}

\begin{figure}[!t]
  \centering
  \includegraphics[width=\textwidth]{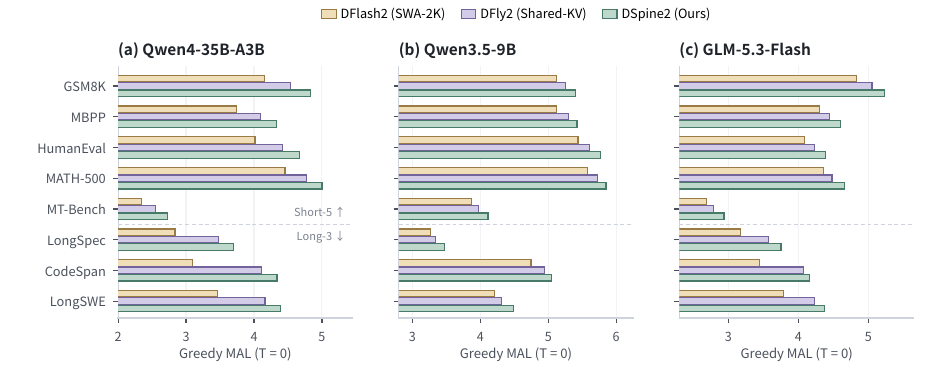}
  \caption{\textbf{Per-suite greedy MAL ($T = 0$) across all eight benchmarks on three hybrid targets} under matched $1.26\text{M}$-trajectory five-epoch training ($N = 1{,}403$ rollouts). DSpine2 leads every benchmark across all three model families ($24 / 24$ suite comparisons).}
  \label{fig:multibackbone}
\end{figure}

\Cref{tab:multibackbone,fig:multibackbone} compare DSpine2 against matched five-epoch baselines trained on the exact same $1.26\text{M}$ on-policy trajectories per target across all eight evaluation benchmarks (additional ablation and stochastic-sampling breakdowns appear in \cref{app:per_bench}).

\begin{table}[!ht]
  \centering
  \caption{\textbf{Controlled 5-epoch multi-backbone comparison across three hybrid foundation models} ($1.26\text{M}$ on-policy trajectories per target, $B = 7$ draft tokens, $N = 1{,}403$ rollouts across $8$ benchmarks). We report per-benchmark greedy MAL ($T = 0.0$) across five short-to-medium suites and three long-context suites alongside overall Macro-8 MAL under greedy ($T = 0$) and stochastic ($T = 1$) decoding. Persistent draft KV is measured at $c = 32, L = 32\text{K}$.}
  \label{tab:multibackbone}
  \footnotesize
  \renewcommand{\arraystretch}{1.13}
  \setlength{\tabcolsep}{3.307pt}
  \begin{tabular}{llrrrrrrrrrr}
    \toprule
    & & \multicolumn{5}{c}{\textbf{Short \& Medium Suites ($T = 0$)}} & \multicolumn{3}{c}{\textbf{Long-Context ($T = 0$)}} & \multicolumn{2}{c}{\textbf{Macro-8}} \\
    \cmidrule(lr){3-7}\cmidrule(lr){8-10}\cmidrule(l){11-12}
    \textbf{Model} & \textbf{Draft KV} & \textbf{GSM8K} & \textbf{MATH} & \textbf{MBPP} & \textbf{HumanEval} & \textbf{MT-Bench} & \textbf{LongSpec} & \textbf{CodeSpan} & \textbf{LongSWE} & $\mathbf{T{=}0}$ & $\mathbf{T{=}1}$ \\
    \midrule
    \multicolumn{12}{l}{\textit{\texttt{Qwen4-35B-A3B}}} \\
    \quad \texttt{DSpark} & $0.31$~GiB & $3.970$ & $4.351$ & $3.627$ & $3.844$ & $2.260$ & $2.657$ & $2.842$ & $3.284$ & $3.354$ & $3.151$ \\
    \quad \texttt{DFlash2} & $0.31$~GiB & $4.155$ & $4.458$ & $3.737$ & $4.016$ & $2.343$ & $2.836$ & $3.098$ & $3.460$ & $3.513$ & $3.250$ \\
    \quad \texttt{DSpine1} & $0.00$~GiB & $4.511$ & $4.685$ & $4.023$ & $4.319$ & $2.460$ & $3.365$ & $4.108$ & $4.147$ & $3.952$ & $3.714$ \\
    \quad \texttt{DFly2} & $0.00$~GiB & $4.538$ & $4.776$ & $4.095$ & $4.418$ & $2.554$ & $3.473$ & $4.107$ & $4.162$ & $4.016$ & $3.818$ \\
    \rowcolor{slatebg}
    \quad \textbf{DSpine2} & $\mathbf{0.00}$~\textbf{GiB} & $\mathbf{4.828}$ & $\mathbf{5.002}$ & $\mathbf{4.329}$ & $\mathbf{4.675}$ & $\mathbf{2.730}$ & $\mathbf{3.697}$ & $\mathbf{4.339}$ & $\mathbf{4.389}$ & $\mathbf{4.249}$ & $\mathbf{4.042}$ \\
    \midrule
    \multicolumn{12}{l}{\textit{\texttt{Qwen3.5-9B}}} \\
    \quad \texttt{DSpark} & $0.63$~GiB & $4.946$ & $5.429$ & $4.939$ & $5.222$ & $3.731$ & $3.147$ & $4.532$ & $4.044$ & $4.499$ & $4.004$ \\
    \quad \texttt{H-Spec} & $0.00$~GiB & $5.069$ & $5.537$ & $5.055$ & $5.382$ & $3.807$ & $3.206$ & $4.751$ & $4.151$ & $4.620$ & $4.105$ \\
    \quad \texttt{DSpine1} & $0.63$~GiB & $5.081$ & $5.526$ & $5.070$ & $5.360$ & $3.834$ & $3.241$ & $4.674$ & $4.187$ & $4.622$ & $4.129$ \\
    \quad \texttt{DFlash2} & $0.63$~GiB & $5.127$ & $5.575$ & $5.117$ & $5.438$ & $3.871$ & $3.272$ & $4.746$ & $4.211$ & $4.670$ & $4.170$ \\
    \quad \texttt{DFly2} & $0.00$~GiB & $5.259$ & $5.726$ & $5.300$ & $5.610$ & $3.978$ & $3.341$ & $4.946$ & $4.315$ & $4.810$ & $4.341$ \\
    \rowcolor{slatebg}
    \quad \textbf{DSpine2} & $\mathbf{0.00}$~\textbf{GiB} & $\mathbf{5.405}$ & $\mathbf{5.851}$ & $\mathbf{5.425}$ & $\mathbf{5.768}$ & $\mathbf{4.113}$ & $\mathbf{3.472}$ & $\mathbf{5.053}$ & $\mathbf{4.488}$ & $\mathbf{4.947}$ & $\mathbf{4.469}$ \\
    \midrule
    \multicolumn{12}{l}{\textit{\texttt{GLM-5.3-Flash}}} \\
    \quad \texttt{DSpark} & $1.25$~GiB & $4.664$ & $4.216$ & $4.181$ & $3.990$ & $2.640$ & $3.114$ & $3.367$ & $3.701$ & $3.734$ & $3.570$ \\
    \quad \texttt{DFlash2} & $1.25$~GiB & $4.836$ & $4.358$ & $4.302$ & $4.088$ & $2.690$ & $3.171$ & $3.447$ & $3.792$ & $3.836$ & $3.691$ \\
    \quad \texttt{DSpine1} & $0.00$~GiB & $4.983$ & $4.404$ & $4.370$ & $4.162$ & $2.738$ & $3.522$ & $4.032$ & $4.181$ & $4.049$ & $3.886$ \\
    \quad \texttt{DFly2} & $0.00$~GiB & $5.051$ & $4.482$ & $4.444$ & $4.231$ & $2.787$ & $3.575$ & $4.072$ & $4.231$ & $4.109$ & $3.988$ \\
    \rowcolor{slatebg}
    \quad \textbf{DSpine2} & $\mathbf{0.00}$~\textbf{GiB} & $\mathbf{5.228}$ & $\mathbf{4.658}$ & $\mathbf{4.602}$ & $\mathbf{4.385}$ & $\mathbf{2.938}$ & $\mathbf{3.753}$ & $\mathbf{4.159}$ & $\mathbf{4.370}$ & $\mathbf{4.261}$ & $\mathbf{4.122}$ \\
    \bottomrule
  \end{tabular}
\end{table}

Across all three hybrid targets and all $24$ target-benchmark pairs (\cref{fig:multibackbone}), DSpine2 ranks first under both greedy and stochastic decoding without allocating a dedicated draft KV cache:
\begin{itemize}[leftmargin=1.5em,itemsep=1.5pt,topsep=2pt]
  \item \textbf{Sparse-KV + GDN MoE (\texttt{Qwen4-35B-A3B}).} Local SWA-$2\text{K}$ drafters (\texttt{DSpark} and \texttt{DFlash2}) fall behind shared-KV \texttt{DFly2} by $0.78$--$0.99$ MAL on long-context workloads because an independent SWA cache cannot inherit target QSA selections or attend beyond $2{,}048$ tokens. Combining Dual-Path Memory over shared QSA caches and GDN states with Token Spine lifts DSpine2 to $4.25$ greedy and $4.04$ sampling Macro-8 MAL, outperforming \texttt{DFlash2} by more than $0.73$ tokens per verification step and leading both \texttt{DSpine1} and full-vocabulary \texttt{DFly2} across every domain.
  \item \textbf{Windowed-GQA + GDN dense hybrid (\texttt{Qwen3.5-9B}).} DSpine2 reaches $4.95$ greedy and $4.47$ sampling Macro-8 MAL, exceeding $5.6$ MAL across math and code suites and outperforming full-vocabulary \texttt{DFly2}, \texttt{DFlash2}, and \texttt{H-Spec}~\citep{jiang2026hspec} on every benchmark. Notably, this five-epoch checkpoint also surpasses official large-corpus pretrained \texttt{DFlash} drafters that maintain $6.5$--$20.0$~GiB of dedicated draft KV cache ($4.78$--$4.86$ greedy and $3.96$--$4.08$ sampling MAL).
  \item \textbf{Compressed DSA-MLA + KDA MoE (\texttt{GLM-5.3-Flash}).} Even when shared-KV \texttt{DFly2} is equipped with its full $11$-layer MLA attentive correction head evaluated sequentially over all $155\text{K}$ vocabulary tokens, DSpine2 improves acceptance across every domain ($4.26$ vs.\ $4.11$ greedy Macro-8 MAL) while eliminating sequential full-vocabulary projections.
\end{itemize}

\subsection{Component Ablations and Linear-State Diagnostics}
\label{sec:exp_ablation}

\begin{figure}[!ht]
  \centering
  \includegraphics[width=\textwidth]{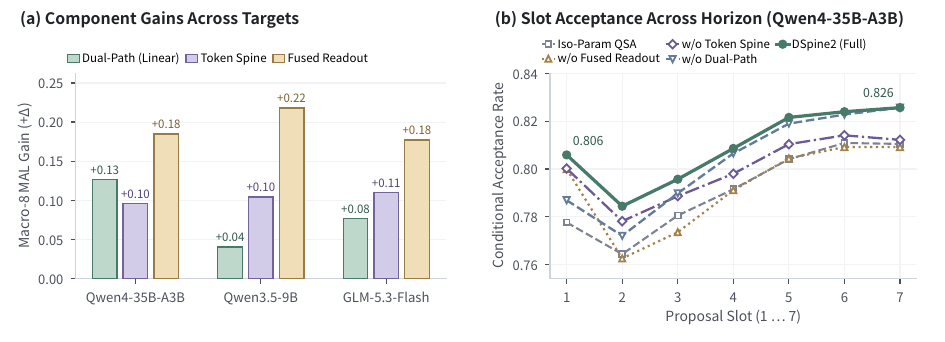}
  \caption{\textbf{Cross-backbone component attribution and slot-horizon acceptance ($N = 1{,}403$).} (a)~Greedy Macro-8 MAL gain contributed by each module across three hybrid targets. (b)~Conditional slot acceptance ($\mathrm{AR}_k$) across proposal slots $1\dots 7$ on \texttt{Qwen4-35B-A3B} ($T = 0$).}
  \label{fig:ablation}
\end{figure}

To quantify the contributions of Dual-Path Memory linear-state continuation, Token Spine, and Fused Readout, \cref{tab:ablation,fig:ablation} report self-referential leave-one-out ablations and parameter-matched pure-attention controls across all three hybrid backbones.

\begin{table}[!ht]
  \centering
  \caption{\textbf{Leave-one-out component ablations and iso-parameter controls by domain} across three hybrid targets ($1.26\text{M}$ trajectories, $5$ epochs, $N = 1{,}403$), grouping \textbf{Math} (\texttt{GSM8K}, \texttt{MATH-500}), \textbf{Code} (\texttt{MBPP}, \texttt{HumanEval}), \textbf{Chat} (\texttt{MT-Bench}), and \textbf{Long-Ctx} (\texttt{LongSpec}, \texttt{CodeSpan}, \texttt{LongSWE}).}
  \label{tab:ablation}
  \footnotesize
  \renewcommand{\arraystretch}{1.13}
  \setlength{\tabcolsep}{8.421pt}
  \begin{tabular}{lrrrrrrr}
    \toprule
    & & \multicolumn{4}{c}{\textbf{Domain Greedy MAL ($T = 0.0$)}} & \multicolumn{2}{c}{\textbf{Overall Macro-8}} \\
    \cmidrule(lr){3-6}\cmidrule(l){7-8}
    \textbf{Target \& Ablation Arm} & \textbf{Params} & \textbf{Math} & \textbf{Code} & \textbf{Chat} & \textbf{Long-Ctx} & $\mathbf{T{=}0.0}$ & $\mathbf{T{=}1.0}$ \\
    \midrule
    \multicolumn{8}{l}{\textit{\texttt{Qwen4-35B-A3B}}} \\
    \rowcolor{slatebg}
    \quad \textbf{DSpine2 (Full)} & $\mathbf{561.0\text{M}}$ & $\mathbf{4.915}$ & $\mathbf{4.502}$ & $\mathbf{2.730}$ & $\mathbf{4.142}$ & $\mathbf{4.249}$ & $\mathbf{4.042}$ \\
    \quad w/o Dual-Path (Linear) & $472.6\text{M}$ & $4.783$ & $4.368$ & $2.606$ & $4.023$ & $4.122$ & $3.918$ \\
    \quad w/o Token Spine & $551.0\text{M}$ & $4.801$ & $4.405$ & $2.675$ & $4.045$ & $4.153$ & $3.948$ \\
    \quad w/o Fused Readout & $519.1\text{M}$ & $4.690$ & $4.295$ & $2.600$ & $3.981$ & $4.064$ & $3.786$ \\
    \quad Iso-Param Pure-QSA (\texttt{FFN-7552}) & $572.7\text{M}$ & $4.624$ & $4.262$ & $2.519$ & $3.895$ & $3.997$ & $3.800$ \\
    \midrule
    \multicolumn{8}{l}{\textit{\texttt{Qwen3.5-9B}}} \\
    \rowcolor{slatebg}
    \quad \textbf{DSpine2 (Full)} & $\mathbf{1{,}359.9\text{M}}$ & $\mathbf{5.628}$ & $\mathbf{5.596}$ & $\mathbf{4.113}$ & $\mathbf{4.338}$ & $\mathbf{4.947}$ & $\mathbf{4.469}$ \\
    \quad w/o Dual-Path (Linear) & $1{,}225.1\text{M}$ & $5.590$ & $5.565$ & $4.052$ & $4.297$ & $4.907$ & $4.427$ \\
    \quad w/o Token Spine & $1{,}336.8\text{M}$ & $5.511$ & $5.487$ & $4.008$ & $4.246$ & $4.843$ & $4.373$ \\
    \quad w/o Fused Readout & $1{,}276.0\text{M}$ & $5.370$ & $5.339$ & $3.891$ & $4.174$ & $4.729$ & $4.117$ \\
    \quad Iso-Param Pure-GQA (Widened FFN) & $1{,}359.3\text{M}$ & $5.483$ & $5.472$ & $3.951$ & $4.195$ & $4.806$ & $4.340$ \\
    \midrule
    \multicolumn{8}{l}{\textit{\texttt{GLM-5.3-Flash}}} \\
    \rowcolor{slatebg}
    \quad \textbf{DSpine2 (Full)} & $\mathbf{2{,}035.3\text{M}}$ & $\mathbf{4.943}$ & $\mathbf{4.493}$ & $\mathbf{2.938}$ & $\mathbf{4.094}$ & $\mathbf{4.261}$ & $\mathbf{4.122}$ \\
    \quad w/o Dual-Path (Linear) & $1{,}759.9\text{M}$ & $4.869$ & $4.429$ & $2.829$ & $4.017$ & $4.185$ & $4.045$ \\
    \quad w/o Token Spine & $2{,}012.2\text{M}$ & $4.800$ & $4.375$ & $2.875$ & $3.995$ & $4.151$ & $4.020$ \\
    \quad w/o Fused Readout & $1{,}951.4\text{M}$ & $4.706$ & $4.298$ & $2.817$ & $3.950$ & $4.084$ & $3.892$ \\
    \bottomrule
  \end{tabular}
\end{table}

\paragraph{Complementary module roles across proposal horizons.}
Removing any major component consistently lowers acceptance across all three backbones (\cref{tab:ablation,fig:ablation}a). Dropping the linear-state path of Dual-Path Memory costs $0.04$--$0.13$ greedy MAL, with the largest drop occurring on sparse-attention \texttt{Qwen4-35B-A3B}; dropping Token Spine costs $0.10$--$0.11$ MAL; and dropping the one-hop SwiGLU refinement in Fused Readout costs $0.18$--$0.22$ greedy MAL and up to $0.35$ MAL under $T = 1.0$ sampling. Reallocating parameter budget into wider pure-attention FFNs (\texttt{Iso-Param Pure-QSA} and \texttt{Iso-Param Pure-GQA}) trails DSpine2 by $0.14$--$0.25$ MAL, confirming that the gains stem from Dual-Path Memory and Token Spine rather than raw parameter count. Across proposal positions (\cref{fig:ablation}b), Dual-Path Memory delivers its sharpest lift on the earliest slots where query-resolved linear-state features immediately sharpen anchor-adjacent predictions, whereas Token Spine and Fused Readout compound across deeper slots to sustain conditional acceptance through slot~$7$.

\paragraph{Sparse-miss and fixed-anchor linear-state diagnostics.}
Two frozen-weight diagnostics on \texttt{Qwen4-35B-A3B} further isolate how the recurrent linear state assists drafting beyond what shared sparse attention provides (\cref{sec:arch_dual_path}). First, when all seven distant source-record tokens are removed from every draft QSA selection list while leaving target computation intact across $128$ long-distance lookup trials, the first-slot logit margin advantage of the intact GDN state over a zeroed state rises from $0.74$ to $1.12$ logits---a paired increase of $+0.38$ logits, or $+0.41$ relative to removing an adjacent unrequested row---while substituting the opposing record's GDN state reverses top-$1$ predictions in $6.25\%$ of trials. Second, replaying greedy drafting from identical target verification boundaries across $832$ eligible rounds on \texttt{GSM8K}, \texttt{MATH-500}, and \texttt{MBPP} ($96$ prompts; \cref{fig:dual_path_probes}c) with historical GDN states restored versus zeroed---retaining hidden taps, shared QSA caches, boundary convolution inputs, and within-block updates---improves cumulative slot agreement by $1.2$--$3.7$ percentage points across slots $1\dots 7$ and raises mean matched draft tokens per round from $4.13$ to $4.32$ ($+0.19$ tokens).

\subsection{Draft Inference Overhead, KV-Paradigm Memory, and Speedups}
\label{sec:exp_overhead}

\begin{figure}[!t]
  \centering
  \includegraphics[width=\textwidth]{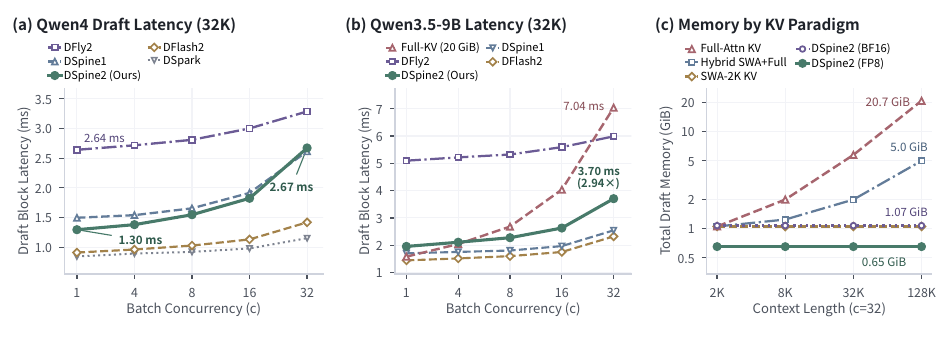}
  \caption{\textbf{Unified SGLang 1.0.0 draft-model latency and KV-paradigm memory scaling.} (a)~Single-block CUDA-Graph draft latency $T_{\mathrm{draft}}$ on \texttt{Qwen4-35B-A3B} at $L = 32\text{K}$ across batch concurrencies $c \in \{1,4,8,16,32\}$. (b)~Draft latency scaling on \texttt{Qwen3.5-9B} at $L = 32\text{K}$, where full-attention draft KV bandwidth grows $4.45\times$ by $c = 32$. (c)~Total resident draft memory (weights, workspace, and persistent draft KV, $\log_2$ scale) across KV paradigms at $c = 32$ from $2\text{K}$ to $128\text{K}$.}
  \label{fig:overhead}
\end{figure}

\paragraph{Total draft memory across KV paradigms.}
Summing draft weights, shortlist buffers, CUDA-Graph workspace, and persistent per-request draft KV caches at batch concurrency $c = 32$ (\cref{fig:overhead}c, with shared target $\mathbf{E}$ and $\mathbf{W}_{\mathrm{lm}}$ adding no extra memory), a five-layer full-attention KV drafter grows linearly from $1.05$~GiB at $2\text{K}$ context to $5.74$~GiB at $32\text{K}$ and $20.74$~GiB at $128\text{K}$, while a hybrid four-SWA-plus-one-full drafter still reaches $4.99$~GiB at $128\text{K}$. Dedicated SWA-$2\text{K}$ caches cap total memory on \texttt{Qwen4-35B-A3B} and add $0.63$--$1.25$~GiB of extra KV on wider \texttt{Qwen3.5-9B} and \texttt{GLM-5.3-Flash} trunks, but lose direct attention beyond $2\text{K}$ tokens and require draft-cache population after PD handoff. On hybrid backbones such as \texttt{Qwen4-35B-A3B}, DSpine2 reads target memory in place without a dedicated draft KV cache, holding a flat footprint of $1.07$~GiB in BF16 and $0.65$~GiB all-in in FP8 from $2\text{K}$ through $128\text{K}$.

\begin{table}[!ht]
  \centering
  \caption{\textbf{Unified SGLang 1.0.0 static CUDA-Graph draft latency $T_{\mathrm{draft}}$ and end-to-end TPOT speedup $\widehat{S}(c, L)$} over $1.00\times$ autoregressive target decoding across three hybrid foundation models (\cref{eq:composed_tpot}; target $T_{\mathrm{AR}}$ and $T_{\mathrm{verify}}$ latencies are listed in \cref{app:arch_timing}). Parentheses denote the draft KV paradigm. On $8$-way tensor-parallel \texttt{GLM-5.3-Flash}, single-stream ($c = 1$) Macro-8 and Long-3 speedups are reported in the $2\text{K}$ and $32\text{K}$ $c = 1$ columns, respectively.}
  \label{tab:draft_overhead}
  \footnotesize
  \renewcommand{\arraystretch}{1.13}
  \setlength{\tabcolsep}{9.824pt}
  \begin{tabular}{llrrrrrrr}
    \toprule
    & & \multicolumn{3}{c}{\textbf{$T_{\mathrm{draft}}$ at $32\text{K}$ (ms)}} & \multicolumn{2}{c}{\textbf{Speedup ($2\text{K}$)}} & \multicolumn{2}{c}{\textbf{Speedup ($32\text{K}$)}} \\
    \cmidrule(lr){3-5}\cmidrule(lr){6-7}\cmidrule(l){8-9}
    \textbf{Target \& Drafter} & \textbf{Extra KV} & $\mathbf{c{=}1}$ & $\mathbf{c{=}8}$ & $\mathbf{c{=}32}$ & $\mathbf{c{=}1}$ & $\mathbf{c{=}32}$ & $\mathbf{c{=}1}$ & $\mathbf{c{=}32}$ \\
    \midrule
    \multicolumn{9}{l}{\textit{\texttt{Qwen4-35B-A3B}}} \\
    \quad \texttt{DSpark} (SWA) & $0.31$~GiB & $\mathbf{0.84}$ & $\mathbf{0.92}$ & $\mathbf{1.15}$ & $2.77\times$ & $2.08\times$ & $2.30\times$ & $2.06\times$ \\
    \quad \texttt{DFlash2} (SWA) & $0.31$~GiB & $0.91$ & $1.03$ & $1.42$ & $2.85\times$ & $2.13\times$ & $2.45\times$ & $2.19\times$ \\
    \quad \texttt{DSpine1} (Shared-KV) & $0.00$~GiB & $1.50$ & $1.66$ & $2.61$ & $2.85\times$ & $2.18\times$ & $2.87\times$ & $2.63\times$ \\
    \quad \texttt{DFly2} (Shared-KV) & $0.00$~GiB & $2.64$ & $2.81$ & $3.29$ & $2.58\times$ & $2.17\times$ & $2.62\times$ & $2.61\times$ \\
    \rowcolor{slatebg}
    \quad \textbf{DSpine2 (Shared-KV)} & $\mathbf{0.00}$~\textbf{GiB} & $1.30$ & $1.55$ & $2.67$ & $\mathbf{3.15\times}$ & $\mathbf{2.34\times}$ & $\mathbf{3.12\times}$ & $\mathbf{2.80\times}$ \\
    \midrule
    \multicolumn{9}{l}{\textit{\texttt{Qwen3.5-9B}}} \\
    \quad Official \texttt{DFlash} (Full-KV) & $20.00$~GiB & $1.58$ & $2.68$ & $7.04$ & $\mathbf{3.75\times}$ & $\mathbf{3.27\times}$ & $2.88\times$ & $2.47\times$ \\
    \quad \texttt{DSpark} (SWA) & $0.63$~GiB & $\mathbf{1.35}$ & $\mathbf{1.46}$ & $\mathbf{2.05}$ & $3.50\times$ & $3.09\times$ & $2.84\times$ & $2.79\times$ \\
    \quad \texttt{DFlash2} (SWA) & $0.63$~GiB & $1.45$ & $1.60$ & $2.32$ & $3.59\times$ & $3.16\times$ & $2.94\times$ & $2.89\times$ \\
    \quad \texttt{DSpine1} (SWA) & $0.63$~GiB & $1.70$ & $1.81$ & $2.55$ & $3.49\times$ & $3.10\times$ & $2.86\times$ & $2.83\times$ \\
    \quad \texttt{DFly2} (Shared-KV) & $0.00$~GiB & $5.10$ & $5.32$ & $5.99$ & $2.88\times$ & $2.80\times$ & $2.36\times$ & $2.65\times$ \\
    \rowcolor{slatebg}
    \quad \textbf{DSpine2 (Shared-KV)} & $\mathbf{0.00}$~\textbf{GiB} & $1.96$ & $2.28$ & $3.70$ & $3.65\times$ & $3.15\times$ & $\mathbf{3.01\times}$ & $\mathbf{2.94\times}$ \\
    \midrule
    \multicolumn{9}{l}{\textit{\texttt{GLM-5.3-Flash}}} \\
    \quad \texttt{DSpark} (SWA) & $1.25$~GiB & $\mathbf{1.28}$ & $\mathbf{1.40}$ & $\mathbf{2.17}$ & $2.96\times$ & -- & $2.69\times$ & -- \\
    \quad \texttt{DFlash2} (SWA) & $1.25$~GiB & $1.41$ & $1.54$ & $2.41$ & $\mathbf{2.99\times}$ & -- & $2.70\times$ & -- \\
    \quad \texttt{DSpine1} (Shared-KV) & $0.00$~GiB & $2.18$ & $2.61$ & $4.81$ & $2.85\times$ & -- & $2.75\times$ & -- \\
    \quad \texttt{DFly2} (Shared-KV) & $0.00$~GiB & $5.31$ & $6.59$ & $10.48$ & $2.08\times$ & -- & $2.00\times$ & -- \\
    \rowcolor{slatebg}
    \quad \textbf{DSpine2 (Shared-KV)} & $\mathbf{0.00}$~\textbf{GiB} & $2.23$ & $3.49$ & $7.95$ & $2.98\times$ & -- & $\mathbf{2.86\times}$ & -- \\
    \bottomrule
  \end{tabular}
\end{table}

\paragraph{Unified SGLang 1.0.0 benchmark and end-to-end TPOT speedups.}
For an apples-to-apples speed evaluation, every drafter is benchmarked inside static CUDA Graph capture on the identical SGLang 1.0.0 runtime (\cref{tab:draft_overhead,fig:overhead}). Baselines execute their official SGLang 1.0.0 implementations---or direct ports onto the same SGLang 1.0.0 $\RMSNorm$, depthwise convolution, FlashAttention, and FlashInfer \texttt{radix\_topk} primitives---under their native candidate strategies, while DSpine2 runs our fused \texttt{sglang\_dspine} operator kernels (\cref{app:arch_timing}). End-to-end TPOT speedup over standard autoregressive target decoding $T_{\mathrm{AR}}$ combines context-matched greedy acceptance $\mathrm{MAL}_{\mathcal{B}(L)}$ (Short-5 at $2\text{K}$, Long-3 at $32\text{K}$, and Macro-8 / Long-3 on single-stream \texttt{GLM-5.3-Flash}) with target verification time $T_{\mathrm{verify}}$ (verifying $B = 7$ draft tokens alongside the anchor):
\begin{equation}
  \widehat{S}(c, L) = \frac{T_{\mathrm{AR}}(c, L)\,\mathrm{MAL}_{\mathcal{B}(L)}}{T_{\mathrm{verify}}(c, L) + T_{\mathrm{draft}}(c, L)}.
  \label{eq:composed_tpot}
\end{equation}
The latency and speedup curves highlight three practical findings across backbones. First, on \texttt{Qwen4-35B-A3B}, DSpine2's $1.30$~ms FP8 draft pass adds under $0.4$~ms at $c = 1$ relative to minimal SWA-$2\text{K}$ drafters, and its substantially higher acceptance yields the strongest TPOT speedups at every concurrency and context length---reaching $3.15\times$ at $2\text{K}$ and $2.80\times$--$3.12\times$ at $32\text{K}$, more than $0.6\times$ faster than \texttt{DFlash2} at $32\text{K}$ (\cref{fig:hero}b). Second, Pass-1 \texttt{Top-1024} candidate shortlisting avoids the seven sequential full-vocabulary projections of shared-KV \texttt{DFly2}, cutting single-stream draft latency by $2.0\times$--$2.6\times$ across all three targets and raising long-context speedup on \texttt{GLM-5.3-Flash} from $2.00\times$ to $2.86\times$. Third, on \texttt{Qwen3.5-9B} at $32\text{K}$ context (\cref{fig:overhead}b), reading a $20$~GiB full-attention draft KV cache causes official \texttt{DFlash} latency to climb $4.45\times$ from $c = 1$ to $c = 32$, whereas DSpine2 sustains $2.94\times$--$3.21\times$ TPOT speedup (peaking at $c = 8$) and leads every baseline across all $32\text{K}$ batch sizes.

\subsection{Large-Scale Scaling, \texttt{SpecDiag} Attribution, and Cross-Family Adaptation}
\label{sec:exp_specdiag}

\begin{figure}[!t]
  \centering
  \includegraphics[width=\textwidth]{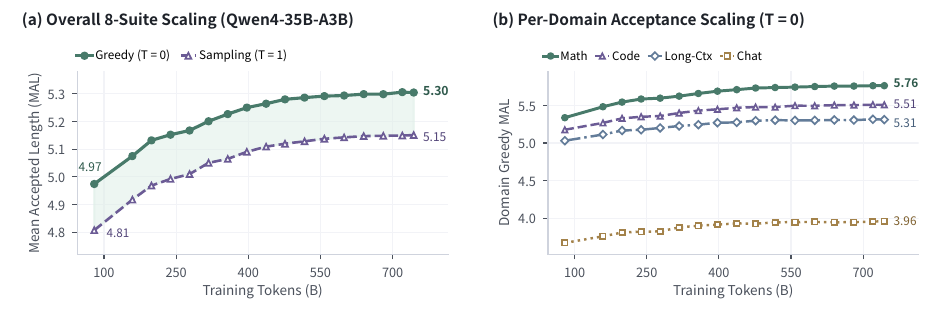}
  \caption{\textbf{Large-scale training-token scaling on \texttt{Qwen4-35B-A3B} ($N = 1{,}403$ eight-suite rollouts).} (a)~Overall eight-benchmark fixed-anchor Macro-8 MAL as a function of cumulative training tokens ($80\text{B}$--$744\text{B}$) under greedy ($T = 0$) and stochastic ($T = 1$) decoding. (b)~Corresponding greedy MAL scaling trajectories broken down across Math, Code, Long-Context, and Chat suites.}
  \label{fig:qwen4_scaling}
\end{figure}

\paragraph{Data-scaling trajectory on \texttt{Qwen4-35B-A3B}.}
\Cref{fig:qwen4_scaling} tracks how acceptance scales with cumulative training tokens across the large-scale training run on \texttt{Qwen4-35B-A3B} ($248\text{B}$ packed tokens per pass over the $261\text{B}$ corpus, reaching $744\text{B}$ training tokens across three passes). Across all periodic eight-benchmark evaluation checkpoints (\cref{fig:qwen4_scaling}a), fixed-anchor Macro-8 acceptance climbs monotonically without early saturation, rising from $4.97$ at $80\text{B}$ tokens to $5.30$ at $744\text{B}$ tokens under greedy decoding and from $4.81$ to $5.15$ under $T = 1$ sampling. Every capability domain improves in lockstep as token volume grows (\cref{fig:qwen4_scaling}b): Math rises from $5.34$ to $5.76$, Code from $5.18$ to $5.51$, Long-Context from $5.03$ to $5.31$, and open-ended Chat from $3.67$ to $3.96$. Evaluated end-to-end under full multi-round speculative rollouts, this large-scale training lifts eight-suite Macro-8 MAL over the five-epoch controlled model from $4.25$ to $4.74$ under greedy decoding ($+11.6\%$) and from $4.04$ to $4.66$ under stochastic sampling ($+15.4\%$).

\begin{figure}[!t]
  \centering
  \includegraphics[width=\textwidth]{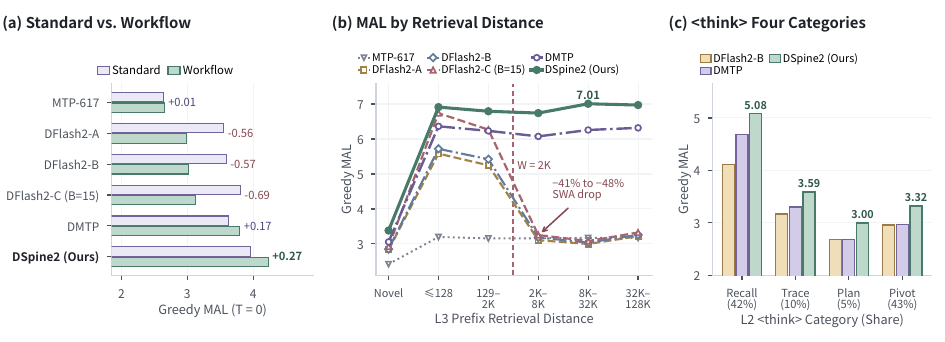}
  \caption{\textbf{Token-level \texttt{SpecDiag} diagnostics on \texttt{Qwen4-35B-A3B} ($3{,}000$ text trajectories, $0$--$128\text{K}$).} (a)~Greedy MAL shift from the Standard Suite ($1{,}000$ prompts) to the Long-Horizon Workflow Suite ($2{,}000$ prompts). (b)~Greedy MAL stratified by \texttt{L3} prefix retrieval distance $d$, contrasting the $41\%$--$48\%$ drop across $W = 2{,}048$ on SWA-$2\text{K}$ drafters with DSpine2's $6.74$--$7.01$ MAL beyond $2\text{K}$. (c)~Greedy MAL across the four \texttt{L2} \texttt{<think>} cognitive categories.}
  \label{fig:specdiag_base}
\end{figure}

\paragraph{Domain-resolved \texttt{SpecDiag} results.}
\Cref{tab:leaderboard} evaluates this scaled checkpoint on the $3{,}000$-trajectory \texttt{SpecDiag} suite against nine open-source baseline configurations (full eight-category breakdowns appear in \cref{tab:app_leaderboard_caps}), where $B$ denotes proposed draft tokens per step excluding the anchor: shared-KV \texttt{DFly2-A} ($B = 5$), four target-native MTP depths (\texttt{Native MTP-314} through \texttt{MTP-617}, $B = 3\dots 6$), three community SWA-$2\text{K}$ \texttt{DFlash2} variants---\texttt{DFlash2-A}\footnote{SpecForge \texttt{DFlash2} implementation: \url{https://github.com/sgl-project/SpecForge}.} ($B = 7$), \texttt{DFlash2-B}\footnote{Block-diffusion \texttt{DFlash} / \texttt{DFlash2} codebase: \url{https://github.com/z-lab/dflash}.} ($B = 7$, long-context fine-tuned), and \texttt{DFlash2-C} ($B = 15$, top-$32$ selector on the same \texttt{DFlash} codebase)---and hybrid \texttt{DMTP}\footnote{Hybrid MTP-conditioned parallel drafter: \url{https://github.com/Sylvan820/sglang-dmtp}.} ($B = 7$, four SWA layers plus one full-attention layer). Without allocating a dedicated draft KV cache, Scaled DSpine2 ($B = 7$) ranks first across every domain and capability category (\texttt{C1}--\texttt{C8}), achieving $4.07$ Balanced and $4.24$ Workflow-Weighted greedy MAL ($3.97$ and $4.14$ under $T = 0.6$ sampling)---well ahead of hybrid \texttt{DMTP}, $15$-token \texttt{DFlash2-C}, and \texttt{Native MTP-617}---while reaching $4.89$ greedy MAL on $160$ Multimodal VL trajectories.

\begin{table}[!ht]
  \centering
  \caption{\textbf{Domain-resolved and aggregate acceptance (MAL) on the \texttt{SpecDiag} $128\text{K}$ suite} ($3{,}000$ text trajectories, $24$--$114{,}098$ prompt tokens; $B$ denotes proposed draft tokens per step excluding the anchor). Major capability domains group \textbf{Code \& SWE} (\texttt{C1}, \texttt{C2}), \textbf{Agent \& Struct.} (\texttt{C3}, \texttt{C7}), \textbf{Math \& STEM} (\texttt{C4}, \texttt{C5}), and \textbf{RAG \& Chat} (\texttt{C6}, \texttt{C8}); full eight-category scores appear in \cref{tab:app_leaderboard_caps}. All models run live in SGLang except $^\dagger$offline top-$128$ replay.}
  \label{tab:leaderboard}
  \footnotesize
  \renewcommand{\arraystretch}{1.14}
  \setlength{\tabcolsep}{6.626pt}
  \begin{tabular}{lclrrrrrrrr}
    \toprule
    & & & \multicolumn{4}{c}{\textbf{Domain Greedy MAL ($T = 0.0$)}} & \multicolumn{2}{c}{\textbf{Greedy ($T{=}0.0$)}} & \multicolumn{2}{c}{\textbf{Sampling ($T{=}0.6$)}} \\
    \cmidrule(lr){4-7}\cmidrule(lr){8-9}\cmidrule(l){10-11}
    \textbf{Configuration} & $\mathbf{B}$ & \textbf{KV} & \textbf{Code} & \textbf{Agent} & \textbf{Math} & \textbf{RAG} & \textbf{Bal.} & \textbf{Wtd.} & \textbf{Bal.} & \textbf{Wtd.} \\
    \midrule
    \texttt{DFly2-A}$^\dagger$ & $5$ & Shared-KV & $2.024$ & $1.752$ & $1.742$ & $1.646$ & $1.791$ & $1.624$ & $1.738$ & $1.580$ \\
    \texttt{Native MTP-314} & $3$ & Target MTP & $2.655$ & $2.655$ & $2.494$ & $2.456$ & $2.563$ & $2.595$ & $2.503$ & $2.537$ \\
    \texttt{Native MTP-415} & $4$ & Target MTP & $2.721$ & $2.712$ & $2.549$ & $2.493$ & $2.616$ & $2.639$ & $2.547$ & $2.585$ \\
    \texttt{Native MTP-516} & $5$ & Target MTP & $2.760$ & $2.723$ & $2.541$ & $2.518$ & $2.636$ & $2.667$ & $2.561$ & $2.593$ \\
    \texttt{Native MTP-617} & $6$ & Target MTP & $2.761$ & $2.741$ & $2.548$ & $2.541$ & $2.647$ & $2.667$ & $2.566$ & $2.602$ \\
    \texttt{DFlash2-A} & $7$ & SWA-$2\text{K}$ & $3.619$ & $3.323$ & $3.158$ & $2.801$ & $3.202$ & $3.014$ & $3.070$ & $2.884$ \\
    \texttt{DFlash2-B} & $7$ & SWA-$2\text{K}$ & $3.652$ & $3.384$ & $3.168$ & $2.835$ & $3.236$ & $3.051$ & $3.136$ & $2.927$ \\
    \texttt{DFlash2-C} & $15$ & SWA-$2\text{K}$ & $3.905$ & $3.546$ & $3.285$ & $2.889$ & $3.379$ & $3.150$ & $3.222$ & $3.018$ \\
    \texttt{DMTP} & $7$ & SWA+Full & $4.163$ & $4.070$ & $3.454$ & $3.324$ & $3.725$ & $3.830$ & $3.551$ & $3.668$ \\
    \rowcolor{slatebg}
    \textbf{DSpine2 (Scaled, Ours)} & $\mathbf{7}$ & \textbf{Shared-KV} & $\mathbf{4.557}$ & $\mathbf{4.434}$ & $\mathbf{3.844}$ & $\mathbf{3.598}$ & $\mathbf{4.070}$ & $\mathbf{4.242}$ & $\mathbf{3.971}$ & $\mathbf{4.143}$ \\
    \bottomrule
  \end{tabular}
\end{table}

\paragraph{Token-level attribution across retrieval distances, \texttt{<think>} categories, and rejection causes.}
\Cref{fig:specdiag_base,tab:specdiag_think} show how \texttt{SpecDiag} disentangles memory and coordination bottlenecks at the token level. Moving from the short-context Standard Suite to the Long-Horizon Workflow Suite (\cref{fig:specdiag_base}a) reduces greedy MAL on \texttt{DFlash2-A}, \texttt{DFlash2-B}, and \texttt{DFlash2-C} by $0.56$--$0.69$ tokens, whereas DSpine2 rises by $+0.27$ tokens from $3.96$ to $4.23$. Stratifying tokens by \texttt{L3} prefix retrieval distance (\cref{fig:specdiag_base}b) pinpoints why: once retrieval distance exceeds $2{,}048$ tokens, context-retrievable MAL drops by $41\%$--$48\%$ across all three SWA-$2\text{K}$ \texttt{DFlash2} variants, whereas DSpine2 sustains $6.74$--$7.01$ MAL from $2\text{K}$ through $128\text{K}$ without the $5.0$~GiB linear-scaling draft KV cache of \texttt{DMTP}, cutting beyond-$2\text{K}$ retrieval rejections by $90\%$ from $35.9$ to $3.6$ per $1\text{K}$ output tokens (\cref{tab:specdiag_think}). Inside internal \texttt{<think>} traces ($46.6\%$ of all output tokens; \cref{fig:specdiag_base}c and \cref{tab:specdiag_think}), the four cognitive categories separate the two architectural gains cleanly. On Grounded Recall \& Verification ($42.0\%$ of \texttt{<think>}), Dual-Path Memory lifts DSpine2 to $5.08$ MAL---roughly a full token ahead of $B = 7$ \texttt{DFlash2-A/B} ($4.00$--$4.11$) and $0.40$ ahead of \texttt{DMTP} ($4.68$)---while boosting structured \texttt{<tool\_call>} JSON acceptance from $3.47$ to $5.34$ MAL. Conversely, on Open Reasoning \& Reflective Pivots ($43.4\%$ of \texttt{<think>}) and Step \& Tool Planning ($5.0\%$), adding a full-attention draft KV layer in \texttt{DMTP} yields almost no improvement over \texttt{DFlash2-B} ($2.97$ vs.\ $2.96$ and $2.68$ vs.\ $2.68$), because mid-thought pivots and action routing depend on intra-block lexical coordination rather than distant copying. Here, DSpine2's Token Spine and Fused Readout lift acceptance to $3.32$ and $3.00$ MAL and lower multi-slot horizon-drift rejections to $84.2$ per $1\text{K}$ tokens, compared with $123.7$--$135.2$ on \texttt{DFlash2-B} and \texttt{DMTP}.

\begin{table}[!ht]
  \centering
  \caption{\textbf{Token-level \texttt{SpecDiag} attribution across \texttt{<think>} cognitive categories, output channels, and \texttt{L3} first-rejection root causes} on \texttt{Qwen4-35B-A3B} ($3{,}000$ trajectories, greedy $T = 0.0$). \texttt{<think>} categories account for $46.6\%$ of generated tokens (Recall $42.0\%$, Trace $9.5\%$, Plan $5.0\%$, Pivot $43.4\%$ of \texttt{<think>}); Prose ($38.8\%$) and Tool JSON ($13.3\%$) cover primary visible output channels. Rightmost columns report first-rejection events per $1\text{K}$ output tokens (lower is better).}
  \label{tab:specdiag_think}
  \footnotesize
  \renewcommand{\arraystretch}{1.13}
  \setlength{\tabcolsep}{8.773pt}
  \begin{tabular}{lrrrrrrrr}
    \toprule
    & \multicolumn{4}{c}{\textbf{\texttt{<think>} Cognitive Categories (MAL $\uparrow$)}} & \multicolumn{2}{c}{\textbf{Visible Channels ($\uparrow$)}} & \multicolumn{2}{c}{\textbf{Rejections / 1K ($\downarrow$)}} \\
    \cmidrule(lr){2-5}\cmidrule(lr){6-7}\cmidrule(l){8-9}
    \textbf{Configuration} & \textbf{Recall} & \textbf{Trace} & \textbf{Plan} & \textbf{Pivot} & \textbf{Prose} & \textbf{Tool JSON} & $\mathbf{>2\text{K}}$ \textbf{Miss} & \textbf{Drift} \\
    \midrule
    \texttt{Native MTP-617} ($B{=}6$) & $2.897$ & $2.483$ & $2.308$ & $2.408$ & $2.623$ & $2.900$ & $34.7$ & $187.3$ \\
    \texttt{DFlash2-A} ($B{=}7$) & $4.002$ & $3.114$ & $2.604$ & $2.935$ & $3.025$ & $3.467$ & $35.9$ & $104.0$ \\
    \texttt{DFlash2-B} ($B{=}7$) & $4.106$ & $3.167$ & $2.677$ & $2.960$ & $3.029$ & $3.472$ & $32.6$ & $123.7$ \\
    \texttt{DFlash2-C} ($B{=}15$) & $4.396$ & $3.269$ & $2.729$ & $3.027$ & $3.135$ & $3.655$ & $34.1$ & $134.2$ \\
    \texttt{DMTP} ($B{=}7$) & $4.682$ & $3.301$ & $2.679$ & $2.974$ & $3.629$ & $4.795$ & $8.3$ & $135.2$ \\
    \rowcolor{slatebg}
    \textbf{DSpine2 (Scaled, $B{=}7$)} & $\mathbf{5.084}$ & $\mathbf{3.588}$ & $\mathbf{2.996}$ & $\mathbf{3.321}$ & $\mathbf{4.018}$ & $\mathbf{5.341}$ & $\mathbf{3.6}$ & $\mathbf{84.2}$ \\
    \bottomrule
  \end{tabular}
\end{table}

\begin{figure}[!ht]
  \centering
  \includegraphics[width=\textwidth]{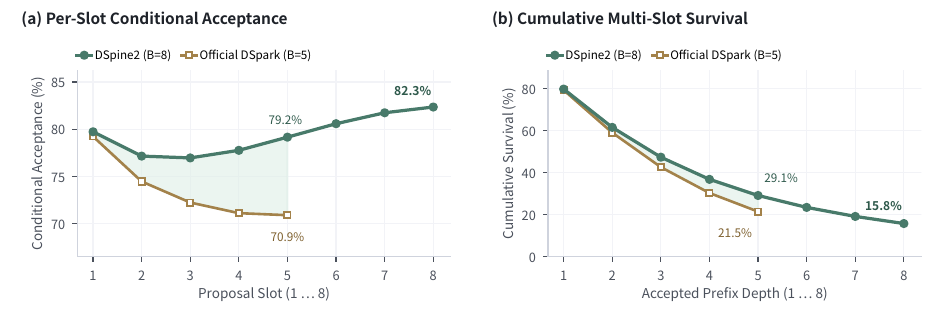}
  \caption{\textbf{Slot-level acceptance on \texttt{DeepSeek-V4.1-Flash} ($2{,}999$ Balanced text trajectories, $T = 0.6$).} (a)~Per-slot conditional acceptance rate across proposal slots $1\dots 8$ for official \texttt{DSpark} ($B = 5$) and DSpine2 ($B = 8$). (b)~Cumulative multi-slot survival rate across accepted prefix depths $1\dots 8$.}
  \label{fig:deepseek_slots}
\end{figure}

\paragraph{Adaptation to attention-only \texttt{DeepSeek-V4.1-Flash}.}
Finally, to test DSpine2's Token Spine and Fused Readout pipeline on an attention-only MLA + MoE target without recurrent linear states, we instantiate DSpine2 with shared sparse MLA KV reading ($\boldsymbol{\gamma}^{(\ell)} = \mathbf{0}$) and a compact $128$-token local SWA window on \texttt{DeepSeek-V4.1-Flash} (\cref{tab:arch_instantiations}). \Cref{tab:transfer,fig:deepseek_slots} compare official \texttt{DSpark} at its native $B = 5$ draft block size against DSpine2 at both matched $B = 5$ and DSpine2's full $B = 8$ draft block size. At matched $B = 5$, DSpine2 improves Balanced and Workflow-Weighted acceptance from $3.33$ and $3.44$ to $3.69$ and $3.88$ MAL ($+10.9\%$ and $+13.0\%$), outperforming \texttt{DSpark} across every text domain and multimodal VL. Slot-level acceptance explains why DSpine2 scales cleanly to a wider $B = 8$ proposal block (\cref{fig:deepseek_slots}): without intra-block token propagation, \texttt{DSpark}'s conditional slot acceptance decays from $79.2\%$ at slot~$1$ to $70.9\%$ by slot~$5$ ($21.5\%$ five-slot survival), whereas DSpine2 sustains $77.0\%$--$82.3\%$ conditional acceptance across all eight slots---reaching $82.3\%$ at slot~$8$---and lifts full $B = 8$ acceptance to $4.13$ Balanced, $4.42$ Workflow-Weighted, and $4.15$ Multimodal VL MAL ($+24.2\%$--$28.5\%$ on text over native \texttt{DSpark}).

\begin{table}[!ht]
  \centering
  \caption{\textbf{Domain-resolved cross-family evaluation on attention-only \texttt{DeepSeek-V4.1-Flash}} ($T = 0.6,\; p = 0.95,\; k = 20$; $2{,}999$ text and $300$ multimodal prompts, where $B$ denotes proposed draft tokens per step excluding the anchor).}
  \label{tab:transfer}
  \footnotesize
  \renewcommand{\arraystretch}{1.14}
  \setlength{\tabcolsep}{4.317pt}
  \begin{tabular}{lcrrrrrrr}
    \toprule
    & & \multicolumn{4}{c}{\textbf{Text Capability Domains}} & & \multicolumn{2}{c}{\textbf{Aggregate Text}} \\
    \cmidrule(lr){3-6}\cmidrule(l){8-9}
    \textbf{Drafter} & $\mathbf{B}$ & \textbf{Code \& SWE} & \textbf{Agent \& Struct.} & \textbf{Math \& STEM} & \textbf{RAG \& Chat} & \textbf{Multimodal VL} & \textbf{Balanced} & \textbf{Weighted} \\
    \midrule
    Official \texttt{DSpark} & $5$ & $3.636$ & $3.511$ & $3.048$ & $3.218$ & $3.494$ & $3.325$ & $3.438$ \\
    DSpine2 (Ours) & $5$ & $3.847$ & $3.891$ & $3.407$ & $3.686$ & $3.708$ & $3.689$ & $3.884$ \\
    \rowcolor{slatebg}
    \textbf{DSpine2 (Ours)} & $\mathbf{8}$ & $\mathbf{4.374}$ & $\mathbf{4.419}$ & $\mathbf{3.724}$ & $\mathbf{4.125}$ & $\mathbf{4.145}$ & $\mathbf{4.129}$ & $\mathbf{4.418}$ \\
    \bottomrule
  \end{tabular}
\end{table}

%% file: sections/6_related_and_conclusion.tex
\FloatBarrier
\section{Related Work and Conclusion}
\label{sec:related}

\subsection{Related Work}
\label{sec:related_work}

\paragraph{Lossless speculative decoding and sequential feature drafting.}
Lossless speculative sampling~\citep{leviathan2023fast,chen2023accelerating} separates candidate proposal from parallel target verification via modified rejection sampling that preserves the exact target distribution. Standalone smaller drafters require separate model orchestration~\citep{miao2024specinfer,xia2024unlocking} and per-request KV cache management~\citep{kwon2023efficient} whose footprint grows linearly with context length~\citep{yang2026longspec}. Multi-head designs attach prediction heads directly to top target states, including Blockwise Parallel Decoding~\citep{stern2018blockwise}, Multi-Token Prediction~\citep{gloeckle2024better}, and \texttt{Medusa}~\citep{cai2024medusa}, whereas \texttt{Hydra}~\citep{ankner2024hydra} and \texttt{DeepSeek-V3}~\citep{deepseek2024v3} add sequential inter-head conditioning. \texttt{EAGLE} drafters~\citep{li2024eagle,li2024eagle2,li2025eagle3} unroll candidate trees across sequential draft passes while maintaining dedicated drafter-side KV caches.

\paragraph{Parallel block drafting and sliding-window memory trade-offs.}
Parallel block drafters such as \texttt{DFlash}~\citep{chen2026dflash} predict an entire block of masked future slots in a single trunk pass. To bound long-context draft cost, \texttt{DFlash2} variants rely on local SWA~\citep{beltagy2020longformer} caches, incurring per-request draft KV memory~\citep{kwon2023efficient,zheng2024sglang}, extra draft prefill or cross-node cache transfer under PD disaggregation and recomputation-free agentic KV reuse~\citep{chen2026attunerrecomputationfreeagenticcontext}, and a $>40\%$ drop on distant context-retrievable tokens, while hybrid \texttt{DMTP} retains a full-attention draft layer whose KV cache still grows linearly with concurrency and context length. For parallel block training, \texttt{D-PACE}~\citep{wu2026dpace} weights slot cross-entropy dynamically; DSpine2 combines survival-weighted \texttt{DPaCE-0.5} with direct raw-trunk supervision so candidate shortlists retain high recall from a single parallel projection.

\paragraph{Target-memory reuse on hybrid linear-sparse backbones.}
Hybrid backbones such as \texttt{Qwen4-35B-A3B}~\citep{qwen4_35b_a3b}, \texttt{Qwen3.5-9B}~\citep{qwen35_9b}, and \texttt{GLM-5.3-Flash}~\citep{glm53_flash} build on state-space duality~\citep{dao2024transformers}, kernelized linear attention~\citep{katharopoulos2020transformers}, fast-weight delta rules~\citep{schlag2021linear}, compact-$\mathrm{WY}$ parallelization~\citep{schreiber1989storage,yang2024parallelizing}, and gated forgetting~\citep{yang2025gated}. On the verification side, \texttt{TreeWY}~\citep{ghantasala2026treewy} solves tree-structured $\mathrm{WY}$ systems during target verification, complementing our drafter-side closed-form block continuation (\cref{prop:nilpotent}), while component-aware self-speculation~\citep{borobia2026component} drafts through a hybrid target's recurrent subgraph alone. Among target-memory-sharing drafters, \texttt{DFly2} reads only target attention KV caches while leaving GDN or KDA states unused; \texttt{H-Spec}~\citep{jiang2026hspec} pairs target KV reuse with Mamba layers seeded solely from the last hidden state; and \texttt{LinearSpec}~\citep{wang2026linearspec} clones upper GDN and attention layers into a sequential proposal head. DSpine2 instead pairs in-place shared attention with boundary-aligned compact-$\mathrm{WY}$ continuation of target GDN or KDA states in Dual-Path Memory and native-space token propagation in Token Spine across model families.

\subsection{Conclusion}
\label{sec:conclusion}

We showed that shared target attention caches and upper recurrent linear states expose direct source records and query-resolved representations at complementary prefix positions, and introduced \textbf{DSpine2}, a parallel block drafter built around Dual-Path Memory, Token Spine, and Fused Readout. By reading target attention KV caches and advancing target linear states directly in place on hybrid backbones while passing sparse native-embedding token expectations before the upper feed-forward layers, DSpine2 avoids dedicated persistent draft KV caches and PD-disaggregation draft prefill while outperforming SWA and shared-KV baselines across every domain on \texttt{Qwen4-35B-A3B}, \texttt{Qwen3.5-9B}, and \texttt{GLM-5.3-Flash}, delivering up to $3.65\times$ end-to-end decoding speedup in SGLang. Finally, scaling across our two-phase $261\text{B}$-token $128\text{K}$ corpus lifts \texttt{Qwen4-35B-A3B} acceptance from $4.25$ to $4.74$ MAL and achieves leading long-context performance across our \texttt{SpecDiag} evaluation and token-attribution framework as well as \texttt{DeepSeek-V4.1-Flash}.

%% file: sections/A_appendix.tex
\makeatletter
\setlength{\@fptop}{0pt}
\setlength{\@fpsep}{10pt plus 2pt minus 2pt}
\setlength{\@fpbot}{0pt plus 1fil}
\makeatother

\section{Formal Architecture, Proofs, and Serving Kernel Details}
\label{app:arch_ledger}

\subsection{Slot Initialization, Dual-Path Memory Continuation, and Nilpotent $\mathrm{WY}$ Proof}
\label{app:arch_entry}
\label{app:arch_dual_path}

Throughout all modules, $\RMSNorm_{\boldsymbol{\gamma},\epsilon}(\mathbf{x}) = \boldsymbol{\gamma} \odot \mathbf{x} / \sqrt{n^{-1}\|\mathbf{x}\|_2^2 + \epsilon}$ with $\epsilon = 10^{-6}$ maps $\mathbf{0} \mapsto \mathbf{0}$. At slot initialization (\cref{sec:arch_backbone}), five evenly spaced intermediate target hidden taps---layers $19, 23, 27, 31, 35$ on \texttt{Qwen4-35B-A3B}, layers $3, 9, 15, 21, 27$ on \texttt{Qwen3.5-9B}, and collapsed four-stream hyper-connection taps on \texttt{GLM-5.3-Flash}---are normalized individually, projected through a validity-masked rank-$512$ $\SiLU$ bottleneck, and added to the normalized final target state to form $\hvec_{\mathrm{fused}} \in \R^d$. Anchor row $i = 0$ applies a zero-initialized gate $\boldsymbol{\gamma}_0 \in \R^d$ via $\hvec_0^{\mathrm{init}} = \evec(x_a) + v_{\mathrm{state}}\,\boldsymbol{\gamma}_0 \odot \mathbf{W}_{eh}[\RMSNorm(\evec(x_a));\, \RMSNorm(\hvec_{\mathrm{fused}})]$, while downstream rows $i \in \{1,\dots,6\}$ combine detached anchor scale $r_a = \sqrt{\max(d^{-1}\|\evec(x_a)\|_2^2, 10^{-6})}$, learned slot embeddings $\mathbf{s}_i \in \R^d$, and zero-initialized per-slot adapters $\mathbf{U}_i\,\SiLU(\mathbf{W}_{\mathrm{slot}, i}[\RMSNorm(\evec(x_a));\, v_{\mathrm{state}}\,\RMSNorm(\hvec_{\mathrm{fused}})])$.

In Dual-Path Memory (\cref{sec:arch_dual_path}), prepending three same-document-masked pre-anchor target states $\mathbf{c}_{-3:-1} \in \R^{3 \times d}$ to draft states $\check{\hvec}_{0:6}^{(\ell)}$ before projection, four-tap causal convolution $\mathbf{w}_{\mathrm{conv}} \in \R^{d_{\mathrm{proj}} \times 4}$, $\SiLU$, and per-head $\ell_2$ normalization produces aligned queries $\tilde{\mathbf{q}}_i \in \R^{d_h}$, keys $\tilde{\mathbf{k}}_i \in \R^{d_h}$, and unnormalized values $\mathbf{v}_i \in \R^{d_h}$ per value head of width $d_h = 128$, alongside scalar log-decay $g_i \le 0$ and write gate $\beta_i \in (0,1)$. Each value head's linear state evolves from $\bar{\Smat}_{a-1} = v_{\mathrm{state}}\Smat_{a-1}^{\mathrm{tgt}}$~\citep{yang2024parallelizing,yang2025gated} via
\begin{equation}
  \Smat_{a+i} = e^{g_i}\bigl(\I - \beta_i \tilde{\mathbf{k}}_i \tilde{\mathbf{k}}_i^\top\bigr)\Smat_{a+i-1} + \beta_i \tilde{\mathbf{k}}_i \mathbf{v}_i^\top,
  \qquad
  L_{ij} = \beta_i \bigl(\tilde{\mathbf{k}}_i^\top \tilde{\mathbf{k}}_j\bigr) \exp(G_i - G_j)\,\mathbf{1}[j < i],
  \label{eq:gdn_recurrence}
\end{equation}
with cumulative log-decay $G_i = \sum_{u=0}^{i} g_u$ and residual $\mathbf{r}_i = \beta_i(\mathbf{v}_i - e^{G_i}\bar{\Smat}_{a-1}^\top \tilde{\mathbf{k}}_i)$ stacked into $\mathbf{r} \in \R^{7 \times d_h}$. Solving $\boldsymbol{\delta} = (\I + \Lmat)^{-1}\mathbf{r}$ yields the parallel readout
\begin{equation}
  \mathbf{o}_{\mathrm{lin}, i} = d_h^{-1/2}\!\left(e^{G_i}\bar{\Smat}_{a-1}^\top \tilde{\mathbf{q}}_i + \sum_{j=0}^{i} e^{G_i - G_j}\bigl(\tilde{\mathbf{k}}_j^\top \tilde{\mathbf{q}}_i\bigr)\boldsymbol{\delta}_j\right),
  \qquad i \in \{0,\dots,6\}.
  \label{eq:gdn_out}
\end{equation}

\begin{proposition}[Seven-Slot Block Specialization of Compact $\mathrm{WY}$ Continuation]
\label{prop:nilpotent}
For any strictly lower-triangular matrix $\Lmat \in \R^{7 \times 7}$ ($L_{ij} = 0$ for $j \ge i$), $\Lmat^7 = \mathbf{0}$ and $(\I + \Lmat)^{-1} = (\I - \Lmat)(\I + \Lmat^2)(\I + \Lmat^4)$. Setting $\boldsymbol{\delta} = (\I - \Lmat)(\I + \Lmat^2)(\I + \Lmat^4)\mathbf{r}$ in \cref{eq:gdn_out} yields $d_h^{-1/2}\Smat_{a+i}^\top \tilde{\mathbf{q}}_i$ identically for all $i \in \{0,\dots,6\}$.
\end{proposition}
\begin{proof}
Because $L_{ij} = 0$ for $j \ge i$, $(\Lmat^p)_{i_0 i_p}$ sums over strictly decreasing chains $6 \ge i_0 > \dots > i_p \ge 0$; no $7$-step chain exists in $\{0,\dots,6\}$, so $\Lmat^7 = \Lmat^8 = \mathbf{0}$ and $(\I + \Lmat)(\I - \Lmat)(\I + \Lmat^2)(\I + \Lmat^4) = \I - \Lmat^8 = \I$. Defining $\boldsymbol{\delta}_i \coloneqq \beta_i(\mathbf{v}_i - e^{g_i}\Smat_{a+i-1}^\top \tilde{\mathbf{k}}_i)$ rewrites \cref{eq:gdn_recurrence} as $\Smat_{a+i} = e^{G_i}\bar{\Smat}_{a-1} + \sum_{j=0}^{i} e^{G_i - G_j}\tilde{\mathbf{k}}_j \boldsymbol{\delta}_j^\top$; substituting this into $\boldsymbol{\delta}_i$ gives $(\I + \Lmat)\boldsymbol{\delta} = \mathbf{r}$, and multiplying by $d_h^{-1/2}\tilde{\mathbf{q}}_i$ yields \cref{eq:gdn_out}.
\end{proof}

On \texttt{Qwen4-35B-A3B}, layer $\ell = 2$ uses parameter-light read-only alignment $d_h^{-1/2}\bar{\Smat}_{a-1}^\top \tilde{\mathbf{q}}_i$ against target GDN layer~$34$, while layers $\ell \in \{3,4\}$ apply $\mathrm{WY}$ continuation against GDN layers~$34$ and $38$ with static gate $\boldsymbol{\gamma}^{(\ell)} = \mathbf{g}_{\mathrm{base}}^{(\ell)}$ initialized to $0.15\mathbf{1}$. On \texttt{Qwen3.5-9B} and \texttt{GLM-5.3-Flash}, layers $\ell \in \{3,4\}$ apply $\mathrm{WY}$ continuation against GDN layers~$26, 30$ and KDA layers~$42, 44$, respectively, with sink-modulated gate $\boldsymbol{\gamma}^{(\ell)} = \mathbf{g}_{\mathrm{base}}^{(\ell)}(1 + 0.5\tanh(w\,s_{\mathrm{sink}} + b))$. In Token Spine (\cref{sec:arch_spine}), the low-rank $\SiLU$ shortlist translator uses rank $r = 384$ at hidden width $d = 2{,}048$ and $r = 512$ at $d = 4{,}096$, feeding an eight-head $512$-dimensional causal ALiBi cross-attention projection.

\paragraph{Causal prefix-intervention protocol and detailed probe statistics.}
In the paired lookup diagnostics of \cref{sec:arch_dual_path} (\cref{fig:dual_path_probes}), we evaluate $100$ prompt pairs ($20$ random seeds across five record-to-anchor distances $d \in \{19, 348, 1{,}239, 3{,}022, 5{,}157\}$ tokens). Each $5{,}922$-token prompt lists $840$ seven-token records (\texttt{Rddd = value}) and terminates in the identical $17$-token query suffix ending at verified anchor \texttt{=}; paired prompts $A$ and $B$ differ only in the single value token of the queried record, while an unrequested-record control $C$ alters the value token of the immediately preceding record. For full-vocabulary first-slot margin $m = z(v_A) - z(v_B)$ prior to candidate truncation, the reported donor shift averages both swap directions, $\tfrac{1}{2}[(m_A - m_{A \leftarrow B}) + (m_{B \leftarrow A} - m_B)]$, holding recipient target hidden taps, four-tap convolution boundary states, sparse QSA selection indices, and anchor token fixed. For GDN interventions on target layers $34$ and $38$, substituting the donor's per-step recurrence inputs $(\tilde{\mathbf{q}}_t, \tilde{\mathbf{k}}_t, \mathbf{v}_t, g_t, \beta_t)$ over the intervened span and replaying \cref{eq:gdn_recurrence} from $t = 0$ to $a - 1$ produces the counterfactual pre-anchor state $\tilde{\Smat}_{a-1}^{(\ell)}$ supplied simultaneously to draft layers $\ell \in \{2,3,4\}$. Across the far-distance regime ($d \in \{3{,}022, 5{,}157\}$), query-minus-record path contrast between GDN and QSA reaches $5.59$ logits and retains $5.06$ logits after subtracting the adjacent unrequested-record control $A \to C$. Under single-token swaps at $d = 5{,}157$ ($20$ independent tables), QSA peaks directly on the distant value token ($0.72$ logits) while GDN stays near zero across the source record and peaks on the final digit of the repeated query key ($2.88$ logits). In the natural-text write-suppression probe (\cref{fig:dual_path_probes}b), zeroing GDN value writes ($\mathbf{v}_t \leftarrow \mathbf{0}$) within distance intervals across $128$ contiguous $6{,}144$-token excerpts increases seven-slot draft negative log-likelihood by $+0.13$~nats/token on the final eight pre-anchor tokens (`1`--`8`), while zeroing writes across all $>2\text{K}$ positions unselected by every QSA layer produces negligible change ($-0.007$~nats/token), confirming that upper GDN states assist drafting via localized pre-anchor summaries rather than universal distant-token backup. Finally, the fixed-anchor replay probe (\cref{fig:dual_path_probes}c) evaluates $832$ verification boundaries with at least seven reference continuation tokens across $96$ prompts ($32$ each from \texttt{GSM8K}, \texttt{MATH-500}, and \texttt{MBPP}), raising per-benchmark matched draft length from $4.69 \to 4.87$ (\texttt{GSM8K}), $4.26 \to 4.46$ (\texttt{MATH-500}), and $3.46 \to 3.62$ (\texttt{MBPP}), or $4.13 \to 4.32$ overall ($+0.19$ tokens).

\subsection{Position-Aware Objective and Fused SGLang Serving Kernels}
\label{app:arch_loss}
\label{app:arch_timing}

For teacher distribution $q_{b,i+1} = \softmax(\mathbf{W}_{\mathrm{lm}}\hvec_{\mathrm{tgt}, b, i})$ and student distribution $p_{b,i+1}$ on block $b$, overlap $\alpha_{b,i} = 1 - \tfrac{1}{2}\|p_{b,i+1} - q_{b,i+1}\|_1 \in [0,1]$ defines detached slot survival $s_{b,i} = 1 - m_{b,i} + m_{b,i}(\tfrac{1}{2} + \tfrac{1}{2}\mathrm{stopgrad}(\alpha_{b,i}))$ ($m_{b,i} \in \{0,1\}$ denoting row validity) and normalized reach weight $\tilde{r}_{b,i} = r_{b,i}(\sum_{j=0}^{6} m_{b,j}) / (\sum_{j=0}^{6} r_{b,j})$ where $r_{b,i} = m_{b,i}\sum_{j=i}^{6} m_{b,j}\prod_{u=0}^{j} s_{b,u}$. Denoting the per-block \texttt{DPaCE-0.5} loss functional by
\begin{equation}
  \begin{aligned}
    \mathcal{D}(p, q) &= \frac{1}{N_{\mathrm{val}}}\sum_{b}\sum_{i=0}^{6} m_{b,i} w_{b,i} \Bigl[\tilde{r}_{b,i}\bigl(-0.10\,c_b \log p_{b, i+1}(y_{b, i+1}^\star) + 0.90\,\|p_{b, i+1} - q_{b, i+1}\|_1\bigr) \\
    &\qquad\qquad + 0.05\,\Bigl(1 - \prod_{u=0}^{i}\bigl(1 - m_{b,u} + m_{b,u}\alpha_{b,u}\bigr)\Bigr)\Bigr],
  \end{aligned}
  \label{eq:dpace_loss}
\end{equation}
DSpine2 optimizes $\mathcal{L}_{\mathrm{total}} = \mathcal{D}(p^{\mathrm{tail}}, q) + 0.25\,\mathcal{D}(p^{\mathrm{raw}}, q) + 0.25\,\mathcal{L}_{\mathrm{KL}}^{\mathrm{spine}}$, where $p^{\mathrm{raw}}_{b,i+1} = \softmax(\mathbf{W}_{\mathrm{lm}}\hvec_{\mathrm{raw}, b, i}^{(L)})$ supervises Pass-1 candidate ranking directly and $\mathcal{L}_{\mathrm{KL}}^{\mathrm{spine}}$ averages forward KL over $\mathcal{C}_{\mathrm{core}}$ across the two Token Spine hops (\cref{eq:spine}).

In our unified SGLang 1.0.0 serving implementation (\cref{tab:draft_overhead}), four draft-side kernel fusions execute inside one static CUDA Graph across \texttt{Qwen4-35B-A3B}, \texttt{Qwen3.5-9B}, and \texttt{GLM-5.3-Flash} without invasive patches to the target model, maintaining $0.9996$ raw-trunk cosine similarity and $100\%$ slot-$0$ token agreement against BF16 reference execution. First, Dual-Path Memory gate vectors $\boldsymbol{\gamma}^{(\ell)}$ are pre-folded into the post-convolution residual $\RMSNorm$ kernel. Second, Token Spine normalization and FP8 blockwise quantization fuse into the upper two layers' post-attention norm. Third, a two-stage L2-resident tile top-$16$ kernel scores $\mathcal{C}_{\mathrm{core}}$ and gathers normalized top-$16$ embeddings directly without an $8{,}192$-column dense matrix multiply. Fourth, Fused Readout (\cref{eq:tail}) fuses predecessor embedding lookup and FP8 quantization ahead of gathered $1{,}024$-way rescoring inside the same CUDA Graph. For \cref{eq:composed_tpot,tab:draft_overhead}, reference $32\text{K}$-context target latencies at $c \in \{1, 8, 32\}$ are $T_{\mathrm{AR}} = 8.10 / 12.85 / 27.40$~ms and $T_{\mathrm{verify}} = 9.45 / 16.30 / 37.80$~ms on \texttt{Qwen4-35B-A3B}, $T_{\mathrm{AR}} = 9.17 / 12.56 / 21.46$~ms and $T_{\mathrm{verify}} = 11.25 / 14.68 / 28.00$~ms on \texttt{Qwen3.5-9B}, and $T_{\mathrm{AR}} = 5.63$~ms, $T_{\mathrm{verify}} = 5.82$~ms at $c = 1$ on $8$-way tensor-parallel \texttt{GLM-5.3-Flash}.

\section{Corpus Decontamination and \texttt{SpecDiag} Construction Details}
\label{app:datasets}
\label{app:specdiag_details}

In the \texttt{SpecDiag} $128\text{K}$ suite (\cref{sec:specdiag}), the Standard Suite draws $1{,}000$ prompts from fifteen held-out evaluation splits spanning \texttt{HumanEval}~\citep{chen2021evaluating}, \texttt{MBPP-test}, \texttt{LiveCodeBench-v6}, \texttt{LongSWE-Bench}, \texttt{CodeSpan}, the five \texttt{LongSpec}~\citep{yang2026longspec} \texttt{LongBench} tasks, \texttt{BFCL-v3}, \texttt{GSM8K-test}~\citep{cobbe2021training}, \texttt{MATH-500}, \texttt{AIME-2024}, \texttt{MMLU-Pro-test}, \texttt{IFEval}, \texttt{Spider-val}, \texttt{MT-Bench}~\citep{zheng2023judging}, and \texttt{WildBench-v2-test}. The Long-Horizon Workflow Suite comprises $2{,}000$ held-out multi-step workflow trajectories decontaminated via SHA-256 prompt-digest filters and $13$-gram content audits that verify zero overlap across both text and multimodal training data. Prompts cover all eight \texttt{L1} capability categories (\texttt{C1}--\texttt{C8}, with $229$--$655$ trajectories per category), and Workflow-Weighted MAL normalizes clipped stratum weights $u_n = \min(25, 1/\max(\pi_n, 10^{-3}))$ over the Workflow Suite. Inside Layer \texttt{L2}, the twelve \texttt{<think>} sub-scenarios group deterministically into Grounded Recall \& Verification (verbatim quote recall, context fact inspection, draft rehearsal), Code, Math \& Outline Tracing (code/CLI trace, quantitative math derivation, structured step outline), Step Planning \& Tool Selection (tool/file routing, English strategy, Chinese/bilingual strategy), and Open Reasoning \& Reflective Pivots (self-correction pivots, English open deduction, Chinese/bilingual open deduction). Under Layer \texttt{L3}, each output token checks the most recent $4$-token (falling back to $3$-token) prefix match whose continuation equals the current token to assign prefix retrieval distance $d$, and applies the priority-ordered rules in \cref{tab:app_l3_rules} at the first rejected slot. \Cref{tab:app_leaderboard_caps} lists the complete per-capability baseline grid corresponding to \cref{tab:leaderboard}.

\begin{table}[!ht]
  \centering
  \caption{\textbf{Priority-ordered \texttt{SpecDiag} \texttt{L3} first-rejection diagnostic rules} at first rejection offset $j \in \{0,\dots,6\}$ with target entropy $H_{\mathrm{tgt}}$ (nats) and prefix retrieval distance $d$.}
  \label{tab:app_l3_rules}
  \footnotesize
  \renewcommand{\arraystretch}{1.13}
  \setlength{\tabcolsep}{9.249pt}
  \begin{tabular}{clll}
    \toprule
    \textbf{Priority} & \textbf{Diagnostic Category} & \textbf{Trigger Condition at First Rejection} & \textbf{Primary Drafting Bottleneck} \\
    \midrule
    $1$ & High Entropy & $H_{\mathrm{tgt}} \ge 1.20$~nats & Irreducible stochastic branching \\
    $2$ & In-Window Retrieval & Prefix match with $d \le 2{,}048$ ($H_{\mathrm{tgt}} < 1.20$) & Local prefix retrieval precision \\
    $3$ & Beyond-2K Retrieval & Prefix match with $d > 2{,}048$ ($H_{\mathrm{tgt}} < 1.20$) & SWA window truncation ($W = 2{,}048$) \\
    $4$ & Protocol / Path & Protocol control or path-reference syntax token & Schema or file-path delimiter shift \\
    $5$ & Slot-0 Easy & Novel token at $j = 0$ with $H_{\mathrm{tgt}} < 0.35$ & Anchor hidden-state alignment \\
    $6$ & Slot-0 Mid-Entropy & Novel token at $j = 0$ with $0.35 \le H_{\mathrm{tgt}} < 1.20$ & Pass-1 shortlist calibration \\
    $7$ & Horizon Drift & Remaining multi-slot rejection at $j \ge 1$ & Multi-slot predecessor exposure drift \\
    \bottomrule
  \end{tabular}
\end{table}

\begin{table}[!ht]
  \centering
  \caption{\textbf{Per-capability (\texttt{C1}--\texttt{C8}) MAL breakdown on the \texttt{SpecDiag} $128\text{K}$ suite} (protocols as in \cref{tab:leaderboard}).}
  \label{tab:app_leaderboard_caps}
  \footnotesize
  \renewcommand{\arraystretch}{1.08}
  \setlength{\tabcolsep}{6.571pt}
  \begin{tabular}{lcrrrrrrrr}
    \toprule
    \textbf{Configuration} & $\mathbf{B}$ & \textbf{C1 Code} & \textbf{C2 SWE} & \textbf{C3 CLI} & \textbf{C4 Math} & \textbf{C5 STEM} & \textbf{C6 RAG} & \textbf{C7 JSON} & \textbf{C8 Bi.} \\
    \midrule
    \multicolumn{10}{l}{\textit{Greedy Decoding ($T = 0.0$)}} \\
    \texttt{DFly2-A}$^\dagger$ & $5$ & $2.145$ & $1.918$ & $1.749$ & $1.871$ & $1.645$ & $1.719$ & $1.755$ & $1.597$ \\
    \texttt{Native MTP-314} & $3$ & $2.592$ & $2.720$ & $2.748$ & $2.563$ & $2.434$ & $2.562$ & $2.564$ & $2.387$ \\
    \texttt{Native MTP-415} & $4$ & $2.634$ & $2.812$ & $2.801$ & $2.624$ & $2.487$ & $2.605$ & $2.637$ & $2.419$ \\
    \texttt{Native MTP-516} & $5$ & $2.678$ & $2.847$ & $2.817$ & $2.631$ & $2.466$ & $2.630$ & $2.637$ & $2.446$ \\
    \texttt{Native MTP-617} & $6$ & $2.672$ & $2.851$ & $2.843$ & $2.629$ & $2.481$ & $2.636$ & $2.646$ & $2.481$ \\
    \texttt{DFlash2-A} & $7$ & $3.642$ & $3.596$ & $3.443$ & $3.389$ & $2.984$ & $2.930$ & $3.203$ & $2.715$ \\
    \texttt{DFlash2-B} & $7$ & $3.594$ & $3.712$ & $3.502$ & $3.417$ & $2.971$ & $2.979$ & $3.261$ & $2.749$ \\
    \texttt{DFlash2-C} & $15$ & $3.846$ & $3.964$ & $3.717$ & $3.634$ & $3.040$ & $3.015$ & $3.377$ & $2.808$ \\
    \texttt{DMTP} & $7$ & $3.771$ & $4.634$ & $4.498$ & $3.711$ & $3.240$ & $3.652$ & $3.689$ & $3.119$ \\
    \rowcolor{slatebg}
    \textbf{DSpine2 (Scaled, Ours)} & $\mathbf{7}$ & $\mathbf{4.199}$ & $\mathbf{4.970}$ & $\mathbf{4.975}$ & $\mathbf{4.155}$ & $\mathbf{3.612}$ & $\mathbf{3.951}$ & $\mathbf{3.971}$ & $\mathbf{3.382}$ \\
    \midrule
    \multicolumn{10}{l}{\textit{Stochastic Sampling ($T = 0.6,\; p = 0.95,\; k = 20$)}} \\
    \texttt{DFly2-A}$^\dagger$ & $5$ & $2.058$ & $1.840$ & $1.656$ & $1.868$ & $1.600$ & $1.665$ & $1.711$ & $1.557$ \\
    \texttt{Native MTP-314} & $3$ & $2.525$ & $2.664$ & $2.685$ & $2.509$ & $2.374$ & $2.517$ & $2.520$ & $2.328$ \\
    \texttt{Native MTP-415} & $4$ & $2.577$ & $2.717$ & $2.745$ & $2.556$ & $2.410$ & $2.560$ & $2.556$ & $2.349$ \\
    \texttt{Native MTP-516} & $5$ & $2.592$ & $2.734$ & $2.774$ & $2.577$ & $2.397$ & $2.563$ & $2.565$ & $2.372$ \\
    \texttt{Native MTP-617} & $6$ & $2.602$ & $2.760$ & $2.753$ & $2.566$ & $2.441$ & $2.571$ & $2.574$ & $2.367$ \\
    \texttt{DFlash2-A} & $7$ & $3.490$ & $3.412$ & $3.176$ & $3.319$ & $2.859$ & $2.813$ & $3.104$ & $2.625$ \\
    \texttt{DFlash2-B} & $7$ & $3.575$ & $3.532$ & $3.258$ & $3.343$ & $2.868$ & $2.889$ & $3.210$ & $2.669$ \\
    \texttt{DFlash2-C} & $15$ & $3.699$ & $3.668$ & $3.455$ & $3.457$ & $2.932$ & $2.933$ & $3.307$ & $2.673$ \\
    \texttt{DMTP} & $7$ & $3.611$ & $4.304$ & $4.309$ & $3.575$ & $3.136$ & $3.547$ & $3.616$ & $2.989$ \\
    \rowcolor{slatebg}
    \textbf{DSpine2 (Scaled, Ours)} & $\mathbf{7}$ & $\mathbf{4.062}$ & $\mathbf{4.776}$ & $\mathbf{4.683}$ & $\mathbf{4.127}$ & $\mathbf{3.518}$ & $\mathbf{3.908}$ & $\mathbf{3.973}$ & $\mathbf{3.331}$ \\
    \bottomrule
  \end{tabular}
\end{table}

\section{Per-Suite Multi-Backbone Breakdown Tables}
\label{app:per_bench}

\Cref{tab:app_q4_8bench,tab:app_q35_8bench,tab:app_glm_8bench} report the complete eight-suite breakdown ($N = 1{,}403$ rollouts) for the controlled $1.26\text{M}$-trajectory five-epoch experiments on \texttt{Qwen4-35B-A3B}, \texttt{Qwen3.5-9B}, and \texttt{GLM-5.3-Flash}.

\begin{table}[!ht]
  \centering
  \caption{\textbf{Per-suite MAL on \texttt{Qwen4-35B-A3B}} ($5\text{L}$ Dense-$6144$, $1.26\text{M}$ trajectories, $5$ epochs, $N = 1{,}403$).}
  \label{tab:app_q4_8bench}
  \footnotesize
  \renewcommand{\arraystretch}{1.10}
  \setlength{\tabcolsep}{5.918pt}
  \begin{tabular}{lrrrrrrrrr}
    \toprule
    \textbf{Model \& Regime} & \textbf{GSM8K} & \textbf{MBPP} & \textbf{HEval} & \textbf{MATH} & \textbf{MTB} & \textbf{LSpec} & \textbf{CSpan} & \textbf{LSWE} & \textbf{Macro-8} \\
    \midrule
    \texttt{DSpark} (SWA-2K, $T{=}0$) & $3.970$ & $3.627$ & $3.844$ & $4.351$ & $2.260$ & $2.657$ & $2.842$ & $3.284$ & $3.3544$ \\
    \texttt{DFlash2} (SWA-2K, $T{=}0$) & $4.155$ & $3.737$ & $4.016$ & $4.458$ & $2.343$ & $2.836$ & $3.098$ & $3.460$ & $3.5128$ \\
    \texttt{DSpine1} (Shared-KV QSA, $T{=}0$) & $4.511$ & $4.023$ & $4.319$ & $4.685$ & $2.460$ & $3.365$ & $4.108$ & $4.147$ & $3.9523$ \\
    \texttt{DFly2} (Shared-KV $5{\times}\text{QSA}$, $T{=}0$) & $4.538$ & $4.095$ & $4.418$ & $4.776$ & $2.554$ & $3.473$ & $4.107$ & $4.162$ & $4.0155$ \\
    Iso-Param Pure-QSA ($T{=}0$) & $4.549$ & $4.107$ & $4.416$ & $4.700$ & $2.519$ & $3.438$ & $4.111$ & $4.138$ & $3.9972$ \\
    DSpine2 w/o Fused Readout ($T{=}0$) & $4.606$ & $4.128$ & $4.462$ & $4.774$ & $2.600$ & $3.528$ & $4.218$ & $4.196$ & $4.0641$ \\
    DSpine2 w/o Dual-Path ($T{=}0$) & $4.699$ & $4.213$ & $4.523$ & $4.868$ & $2.606$ & $3.558$ & $4.231$ & $4.279$ & $4.1220$ \\
    DSpine2 w/o Token Spine ($T{=}0$) & $4.723$ & $4.239$ & $4.572$ & $4.878$ & $2.675$ & $3.613$ & $4.237$ & $4.284$ & $4.1527$ \\
    \rowcolor{slatebg}
    \textbf{DSpine2 (Ours, $T{=}0$)} & $\mathbf{4.828}$ & $\mathbf{4.329}$ & $\mathbf{4.675}$ & $\mathbf{5.002}$ & $\mathbf{2.730}$ & $\mathbf{3.697}$ & $\mathbf{4.339}$ & $\mathbf{4.389}$ & $\mathbf{4.2487}$ \\
    \midrule
    \texttt{DSpine1} (Shared-KV QSA, $T{=}1$) & $4.384$ & $3.820$ & $4.069$ & $4.453$ & $2.359$ & $3.230$ & $3.727$ & $3.666$ & $3.7135$ \\
    \texttt{DFly2} (Shared-KV $5{\times}\text{QSA}$, $T{=}1$) & $4.465$ & $3.945$ & $4.210$ & $4.567$ & $2.477$ & $3.372$ & $3.774$ & $3.736$ & $3.8183$ \\
    \rowcolor{slatebg}
    \textbf{DSpine2 (Ours, $T{=}1$)} & $\mathbf{4.738}$ & $\mathbf{4.167}$ & $\mathbf{4.442}$ & $\mathbf{4.788}$ & $\mathbf{2.657}$ & $\mathbf{3.612}$ & $\mathbf{4.001}$ & $\mathbf{3.928}$ & $\mathbf{4.0416}$ \\
    \bottomrule
  \end{tabular}
\end{table}

\begin{table}[!ht]
  \centering
  \caption{\textbf{Per-suite MAL on \texttt{Qwen3.5-9B}} ($5\text{L}$ Dense-$8192$, $1.26\text{M}$ trajectories, $5$ epochs, $N = 1{,}403$).}
  \label{tab:app_q35_8bench}
  \footnotesize
  \renewcommand{\arraystretch}{1.10}
  \setlength{\tabcolsep}{5.918pt}
  \begin{tabular}{lrrrrrrrrr}
    \toprule
    \textbf{Model \& Regime} & \textbf{GSM8K} & \textbf{MBPP} & \textbf{HEval} & \textbf{MATH} & \textbf{MTB} & \textbf{LSpec} & \textbf{CSpan} & \textbf{LSWE} & \textbf{Macro-8} \\
    \midrule
    \texttt{DSpark} (SWA-2K, $T{=}0$) & $4.946$ & $4.939$ & $5.222$ & $5.429$ & $3.731$ & $3.147$ & $4.532$ & $4.044$ & $4.4988$ \\
    \texttt{H-Spec} (Shared-KV, $T{=}0$) & $5.069$ & $5.055$ & $5.382$ & $5.537$ & $3.807$ & $3.206$ & $4.751$ & $4.151$ & $4.6197$ \\
    \texttt{DSpine1} (SWA-2K, $T{=}0$) & $5.081$ & $5.070$ & $5.360$ & $5.526$ & $3.834$ & $3.241$ & $4.674$ & $4.187$ & $4.6217$ \\
    \texttt{DFlash2} (SWA-2K, $T{=}0$) & $5.127$ & $5.117$ & $5.438$ & $5.575$ & $3.871$ & $3.272$ & $4.746$ & $4.211$ & $4.6696$ \\
    \texttt{DFly2} (Shared-KV, $T{=}0$) & $5.259$ & $5.300$ & $5.610$ & $5.726$ & $3.978$ & $3.341$ & $4.946$ & $4.315$ & $4.8096$ \\
    Iso-Param Pure-GQA ($T{=}0$) & $5.254$ & $5.299$ & $5.645$ & $5.712$ & $3.951$ & $3.341$ & $4.915$ & $4.329$ & $4.8058$ \\
    DSpine2 w/o Fused Readout ($T{=}0$) & $5.150$ & $5.169$ & $5.510$ & $5.590$ & $3.891$ & $3.314$ & $4.937$ & $4.269$ & $4.7289$ \\
    DSpine2 w/o Token Spine ($T{=}0$) & $5.282$ & $5.331$ & $5.643$ & $5.740$ & $4.008$ & $3.395$ & $4.967$ & $4.375$ & $4.8425$ \\
    DSpine2 w/o Dual-Path ($T{=}0$) & $5.358$ & $5.391$ & $5.738$ & $5.822$ & $4.052$ & $3.432$ & $5.036$ & $4.423$ & $4.9065$ \\
    \rowcolor{slatebg}
    \textbf{DSpine2 (Ours, $T{=}0$)} & $\mathbf{5.405}$ & $\mathbf{5.425}$ & $\mathbf{5.768}$ & $\mathbf{5.851}$ & $\mathbf{4.113}$ & $\mathbf{3.472}$ & $\mathbf{5.053}$ & $\mathbf{4.488}$ & $\mathbf{4.9469}$ \\
    \midrule
    \texttt{DSpine1} (SWA-2K, $T{=}1$) & $4.680$ & $4.685$ & $5.020$ & $5.113$ & $3.505$ & $3.008$ & $3.541$ & $3.483$ & $4.1293$ \\
    \texttt{DFly2} (Shared-KV, $T{=}1$) & $4.926$ & $4.931$ & $5.286$ & $5.375$ & $3.689$ & $3.141$ & $3.736$ & $3.643$ & $4.3409$ \\
    \rowcolor{slatebg}
    \textbf{DSpine2 (Ours, $T{=}1$)} & $\mathbf{5.042}$ & $\mathbf{5.067}$ & $\mathbf{5.419}$ & $\mathbf{5.485}$ & $\mathbf{3.816}$ & $\mathbf{3.266}$ & $\mathbf{3.875}$ & $\mathbf{3.784}$ & $\mathbf{4.4692}$ \\
    \bottomrule
  \end{tabular}
\end{table}

\begin{table}[!ht]
  \centering
  \caption{\textbf{Per-suite MAL on \texttt{GLM-5.3-Flash}} ($5\text{L}$ Dense-$12288$, $1.26\text{M}$ trajectories, $5$ epochs, $N = 1{,}403$).}
  \label{tab:app_glm_8bench}
  \footnotesize
  \renewcommand{\arraystretch}{1.10}
  \setlength{\tabcolsep}{5.918pt}
  \begin{tabular}{lrrrrrrrrr}
    \toprule
    \textbf{Model \& Regime} & \textbf{GSM8K} & \textbf{MBPP} & \textbf{HEval} & \textbf{MATH} & \textbf{MTB} & \textbf{LSpec} & \textbf{CSpan} & \textbf{LSWE} & \textbf{Macro-8} \\
    \midrule
    \texttt{DSpark} (SWA-2K, $T{=}0$) & $4.664$ & $4.181$ & $3.990$ & $4.216$ & $2.640$ & $3.114$ & $3.367$ & $3.701$ & $3.7341$ \\
    \texttt{DFlash2} (SWA-2K, $T{=}0$) & $4.836$ & $4.302$ & $4.088$ & $4.358$ & $2.690$ & $3.171$ & $3.447$ & $3.792$ & $3.8356$ \\
    \texttt{DSpine1} (Shared-KV DSA, $T{=}0$) & $4.983$ & $4.370$ & $4.162$ & $4.404$ & $2.738$ & $3.522$ & $4.032$ & $4.181$ & $4.0490$ \\
    \texttt{DFly2} (Shared-KV + MLA, $T{=}0$) & $5.051$ & $4.444$ & $4.231$ & $4.482$ & $2.787$ & $3.575$ & $4.072$ & $4.231$ & $4.1092$ \\
    DSpine2 w/o Fused Readout ($T{=}0$) & $4.954$ & $4.407$ & $4.189$ & $4.457$ & $2.817$ & $3.587$ & $4.073$ & $4.191$ & $4.0844$ \\
    DSpine2 w/o Token Spine ($T{=}0$) & $5.047$ & $4.474$ & $4.276$ & $4.552$ & $2.875$ & $3.653$ & $4.084$ & $4.249$ & $4.1512$ \\
    DSpine2 w/o Dual-Path ($T{=}0$) & $5.179$ & $4.534$ & $4.324$ & $4.560$ & $2.829$ & $3.644$ & $4.106$ & $4.301$ & $4.1847$ \\
    \rowcolor{slatebg}
    \textbf{DSpine2 (Ours, $T{=}0$)} & $\mathbf{5.228}$ & $\mathbf{4.602}$ & $\mathbf{4.385}$ & $\mathbf{4.658}$ & $\mathbf{2.938}$ & $\mathbf{3.753}$ & $\mathbf{4.159}$ & $\mathbf{4.370}$ & $\mathbf{4.2614}$ \\
    \midrule
    \texttt{DSpine1} (Shared-KV DSA, $T{=}1$) & $4.810$ & $4.162$ & $4.048$ & $4.214$ & $2.620$ & $3.435$ & $3.788$ & $4.016$ & $3.8864$ \\
    \texttt{DFly2} (Shared-KV + MLA, $T{=}1$) & $4.942$ & $4.278$ & $4.171$ & $4.338$ & $2.702$ & $3.519$ & $3.849$ & $4.108$ & $3.9884$ \\
    \rowcolor{slatebg}
    \textbf{DSpine2 (Ours, $T{=}1$)} & $\mathbf{5.077}$ & $\mathbf{4.420}$ & $\mathbf{4.302}$ & $\mathbf{4.492}$ & $\mathbf{2.845}$ & $\mathbf{3.669}$ & $\mathbf{3.958}$ & $\mathbf{4.215}$ & $\mathbf{4.1221}$ \\
    \bottomrule
  \end{tabular}
\end{table}